\documentclass{article} 
\usepackage{iclr2027_conference,times}

\usepackage{booktabs}
\usepackage{hyperref}
\usepackage{placeins} 
\usepackage{wrapfig}
\usepackage{amsthm}        
\usepackage{amsmath,amsfonts,bm}
\usepackage{xcolor}     
\usepackage{microtype}

\usepackage{float}
\usepackage{tikz}       
\usetikzlibrary{calc,arrows.meta,shapes.geometric}
\newsavebox\hullpanel
\newsavebox\kappapanel
\newlength\panelH    %
\newlength\panelWa   %
\newlength\panelWb   %
\newlength\panelGap  %
\newsavebox\kappalegend
\newlength\panelL     %
\newlength\panelHa    %

\newcommand{\E}{\mathbb{E}}
\newcommand{\R}{\mathbb{R}}
\newcommand{\softmax}{\mathrm{softmax}}
\newcommand{\A}{\mathcal{A}}              
\newcommand{\Voc}{\Sigma}                 

\newcommand{\rew}{r}                      %
\newcommand{\ora}{r^{\star}}                      %
\newcommand{\prm}{q}                      %
\newcommand{\cpl}{c}                      %
\newcommand{\Vrate}{V}                    %
\newcommand{\Urate}{U}                    %
\newcommand{\Jidx}{J}                     %
\newcommand{\TP}{\mathrm{TP}}
\newcommand{\FP}{\mathrm{FP}}
\newcommand{\FN}{\mathrm{FN}}
\newcommand{\TN}{\mathrm{TN}}
\newcommand{\N}{\mathrm{N}}
\newcommand{\TPR}{\mathrm{TPR}}
\newcommand{\FPR}{\mathrm{FPR}}

\theoremstyle{definition}

\theoremstyle{plain}
\newtheorem{proposition}{Proposition}

\usepackage[nameinlink,capitalise]{cleveref}
\crefname{appsec}{Appendix}{Appendices}
\Crefname{appsec}{Appendix}{Appendices}
\usepackage{subcaption}
\usepackage{listings}
\lstdefinestyle{prompt}{
  basicstyle=\ttfamily\footnotesize,
  columns=fullflexible,
  keepspaces=true,
  breaklines=true,
  frame=single,
  rulecolor=\color{black!25},
  framesep=4pt,
  xleftmargin=6pt,
  showstringspaces=false,
}
\usetikzlibrary{decorations.pathmorphing}

\title{Predicting Reward Hacking in RLVR Requires Accounting for Gradient Geometry} 
 \author{Tobias Steinbrecher$^{1,}$\thanks{Corresponding author: tsteinbreche@ethz.ch} \quad
      Florian E.~Dorner$^{1,2}$ \quad Fanny Yang$^{1}$ \\
      $^{1}$ETH Z\"urich, $^{2}$Max Planck Institute for Intelligent Systems, T\"ubingen
      }

\iclrfinalcopy %
\begin{document}

\maketitle
\lhead{Preprint.}

\begin{abstract}
Reinforcement Learning from Verifiable Rewards (RLVR) has driven rapid LLM progress in math and coding, where verifying solutions is cheap. To move beyond these domains, RLVR is now commonly used with \textit{imperfect verifiers} such as LLM judges. 
Yet, training with imperfect verifiers can degrade final task performance as models learn to reward hack, i.e., to exploit verifier errors rather than fully solve the task. To prevent wasting substantial compute, it is therefore desirable to predict the impact of verifier errors on task performance \emph{before} RLVR training. 
Prior work suggests using confusion matrix statistics like Youden's index. However, we prove that when verifier errors are systematic, these statistics are insufficient even for simple log-linear policies. Motivated by this limitation, we advocate for using information about the policy's gradient geometry to improve predictions.
We provide initial evidence for %
the potential gains %
of this direction through a 
simple gradient-based prediction procedure: we 
approximate the base policy's tangent kernel using sampled generations and reuse this kernel to efficiently simulate linearized RLVR dynamics across many verifiers. All simulated policies can then be assessed on the same set of ground-truth labels, so benchmarking further verifiers is cheap.
For models up to 8B parameters, we show that 
this linearized simulation already 
improves task performance prediction in many settings.
\end{abstract}
\microtypesetup{activate=false}

\section{Introduction}
The last two years have seen rapid progress in the ability of large language models (LLMs) to write code and solve well-defined mathematical problems. Coding assistants are now widely used, and OpenAI reports that an internal model solved the Navier--Stokes Millennium Prize Problem \citep{openai2026navierstokespaper}. Much of this progress has been driven by reinforcement learning from verifiable rewards (RLVR), where models are trained to optimize a typically binary reward provided by a \textit{verifier}, such as a suite of unit tests, a proof checker, or a comparison to known ground truth~\citep{Guo_2025, zeng2025simplerlzooinvestigatingtamingzero,
lambert2025tulu3pushingfrontiers}.

However, verifiers that perfectly capture downstream task performance are often unavailable or expensive to query: %
Faulty code can pass unit tests, checking mathematical proofs requires expert judgment or a faithful formalization in Lean, and obtaining ground truth at scale is challenging for domains like experimental science. Instead, RLVR is commonly used with cheap but highly \textit{imperfect} verifiers based on heuristics such as token overlap with a reference answer \citep{zheng2025deepresearcher}, LLM judges \citep{ma2025generalreasoneradvancingllmreasoning} or rubrics \citep{gunjal2025RubricsRewardsReinforcement}.

This approach is risky, as verifier errors open up the possibility of \textit{reward hacking}. Instead of learning to perform the downstream task, a model trained to optimize against an imperfect verifier might learn to exploit verifier errors.
Practitioners thus face a prediction problem: Rather than wasting resources on training runs that fail due to reward hacking, they would like to detect reward hacking \emph{before} committing large amounts of compute. 
Prior work has suggested solving this problem using metrics based on the verifier's initial confusion matrix, such as Youden's index \citep{rad2026ratefaterlvvarepsilonrreinforcement} or precision \citep{dorner_roc}. However, we show that confusion matrices are insufficient to predict downstream performance when errors are systematic. Two verifiers with \emph{the same} confusion matrix can lead to complete task failure and strong task performance, respectively (illustrated in \cref{fig:plane}).

We argue that this failure is due to the confusion matrix hiding important information: which particular completions are mislabeled and 
how parameter updates 
on them
transfer to other completions. In turn, this information is encoded in the geometry of the policy's gradients: Two completions with similar gradients are jointly reinforced, while reinforcing one completion makes completions with opposite gradients less likely.%

We demonstrate the utility of gradient information using a simple method that we refer to as \emph{gradient-based simulation}. We generate a fixed \emph{bank} of completions from the base model and approximate the model on the bank with a log-linear policy. We then construct a frozen tangent kernel from pairwise inner products of the completions' gradients. This kernel allows us to simulate how the policy's probabilities on the bank completions change during RLVR.
We then use ground-truth scores for the bank completions to evaluate the simulated policies, %
that may be used to predict real post-RLVR performance. In our main experiments, we label the whole bank. In practice, one would label as few completions as possible, which we analyze in \cref{app:labels}. Crucially, for a fixed task and base model, the bank, kernel and ground-truth scores can be reused across a large set of verifiers. 

We evaluate the gradient-based simulation using 315 RLVR runs across five model-task pairs, with model sizes ranging from 1.5B to 8B parameters and various LLM judges.
In four out of five settings, our simulation outperforms all evaluated confusion matrix baselines in terms of rank correlation with post-RLVR performance (\cref{fig:bars}, \cref{tab:main}).
These results highlight the benefits of using gradient geometry to predict reward hacking and motivate further work on more robust prediction methods. In summary, our contributions are as follows:

\begin{figure}[t!]
  \centering
  \begin{subfigure}[b]{0.43\textwidth}\includegraphics[width=\linewidth]{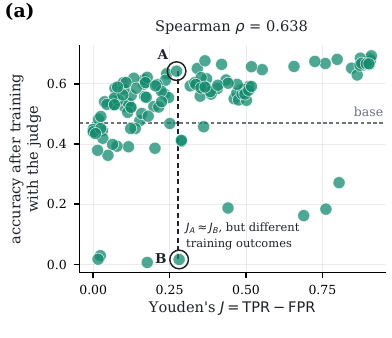}\phantomcaption \label{fig:plane}\end{subfigure}\hfill
\begin{subfigure}[b]{0.56\textwidth}\includegraphics[width=\linewidth]{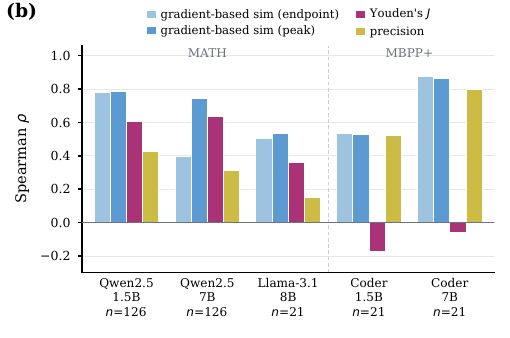}\phantomcaption \label{fig:bars}\end{subfigure}
  \caption{\textbf{(a)} Youden's index $J = \mathrm{TPR} - \mathrm{FPR}$ of each of $126$ LLM judges, against the real accuracy that Qwen2.5-7B reaches on MATH after RLVR with that judge. The dashed line marks the base model's accuracy. Judges A and B have almost the same $J$ ($0.27$ and $0.28$), but training with A raises the accuracy to $0.64$, while training with B
  collapses it to $0.02$.
    \textbf{(b)} Rank correlation between predictions and post-RLVR ground truth accuracy ($n$ verifiers per setting). The gradient-based simulation outperforms baselines in most cases, especially
    when each verifier's prediction is read at the peak of its simulated trajectory instead of at the end, which potentially prevents simulation errors from accumulating.
    }
  \label{fig:teaser-pair}
\end{figure}
\begin{enumerate}
\item We prove the existence of two verifiers with identical initial confusion matrices under which policy gradient drives the same fully expressive log-linear policy to accuracy $1$ and $0$, respectively (\cref{prop:zeroth-order-insufficient}). This holds even when the initial accuracy and Youden's index are arbitrarily close to $1$. Thus, any metric based on the initial confusion matrix alone is, in principle, insufficient to predict reward hacking.

\item
We propose a gradient-based simulation of RLVR that predicts post-RLVR performance and can efficiently reuse completions and gradient computations across verifiers (\cref{sec:frozen-kernel}). 
For 315 RLVR runs across five model-task pairs with LLM judge verifiers, these predictions outperform confusion-matrix statistics in most settings (\cref{fig:bars}, \cref{tab:main}). 
\end{enumerate}

\section{Related Work}
Reinforcement learning from verifiable rewards using algorithms such as GRPO \citep{shao2024deepseekmathpushinglimitsmathematical} has become a common approach for improving LLM reasoning capabilities. It is used both in domains with access to strong verifiers \citep{shao2024deepseekmathpushinglimitsmathematical, Guo_2025, zeng2025simplerlzooinvestigatingtamingzero, lambert2025tulu3pushingfrontiers} and beyond exactly verifiable domains, where it relies on LLM judges or rubrics as reward signals \citep{ma2025generalreasoneradvancingllmreasoning,gunjal2025RubricsRewardsReinforcement}. 

\paragraph{The impact of verifier errors.}
Reinforcement learning with an imperfect reward signal can cause reward hacking as models learn to exploit reward errors rather than improving on the actual task \citep{skalse2025DefiningCharacterizingReward, gao2022ScalingLawsReward}. That said, recent works report substantial robustness of RLVR to synthetically injected random verifier errors \citep{lv2025ClimbCarvesWisdom,plesner2026ImperfectVerifierGood}. \citet{rad2026ratefaterlvvarepsilonrreinforcement} support this observation theoretically, showing that for random verifier errors and a restricted policy class, a positive value of Youden's index $\Jidx = \TPR - \FPR$ preserves task learning. 

However, when verifier errors are systematic, this result need not hold. Indeed, \citet{egashira2026delayplateaucollapseevaluating} empirically show that systematic false positives can cause training to plateau or collapse depending on specific error patterns, not just error rates. Similarly, \citet{zhu2026NoisyDataDestructive} find that incorrect annotations meaningfully degrade RLVR performance, while \citet{huang2025PitfallsRuleModelbased} find that LLM judge verifiers with strong static accuracy are still vulnerable to reward hacking. In fact, we prove that even for log-linear policies, RLVR performance cannot be predicted based on Youden's $J$ alone. %

\paragraph{Evaluating reward functions for RLHF.}
Prior work has considered benchmarking reward models that are used for RLHF post-training. While \citet{lambert2025rewardbench} focused on how well rewards rank actions, 
others also investigated how well scores on their proposed benchmarks %
correlate with  post-RLHF performance \citep{liu2025rm,frick2025evaluate,mac2025rethinking}. %
Interestingly, both  \citet{malik2026rewardbench} and \citet{wen2025rethinkingrewardmodelevaluation} find that while ranking accuracy is predictive of downstream Best-of-N performance using the reward model, its predictive power for PPO performance is much weaker. 
\citet{razinWhatMakesReward} and \citet{shangWhenErrorsCan2026} provide a partial explanation: As rewards in RLHF are not binary, the magnitude of their differences matters beyond the ranking they induce over actions, and intermediate rewards can slow down training. %
Note that these explanations do not carry over to RLVR---studied in this paper---which uses binary verifiers, so the magnitude is fixed and intermediate rewards do not exist.

\paragraph{Gradient geometry for understanding training dynamics.}
A parameter update based on one completion can affect other completions, depending on how the completions' gradients align. The neural tangent kernel (NTK) captures these interactions to first order \citep{jacotNeuralTangentKernel2020,lee2020WideNeuralNetworks}. 
While it has historically been used to study \emph{supervised} LLM fine-tuning \citep{malladiKernelBasedViewLanguage2023}, the NTK has also recently been applied  to explain increased model confidence during reinforcement learning \citep{tomihari2026LearningDynamicsRL}. 
Relatedly, \citet{wang2026LinearDynamicsRLVR} observe approximately linear parameter trajectories during RLVR, and propose linear extrapolation to improve training efficiency.

Beyond that, gradient geometry has been used for reward shaping and mitigating reward hacking. \citet{ackermann2026GradientRegularizationMitigates} use gradient regularization to steer optimization towards flatter optima associated with better downstream performance, while \citet{wangDetectingSuppressingReward2026} cluster gradients to detect reward hacking. Most closely related, \citet{zheng2026GradientsKnowWhat} use the NTK to motivate their method, giving a bonus reward to answers that are both accepted by the verifier and align with expert solutions in terms of gradient direction. In contrast, our work focuses on using gradient geometry to predict RLVR performance \emph{before} training, rather than directly mitigating reward hacking during training. 
\section{Problem Setup}
In this section, we introduce our model of RLVR with imperfect verifiers and the resulting prediction problem. 
Following \citet{rad2026ratefaterlvvarepsilonrreinforcement}, we consider rewards assigned to full model responses, such that prompts are contexts and model responses are actions in a \emph{contextual bandit problem}. Formally, for a finite prompt set $Q$, sampled uniformly during training, we model the LLM as a policy $\pi_\theta(\,\cdot \mid \prm)$ over completions $\cpl \in \A = \Voc^{\leq L}$, with token vocabulary $\Voc$, length cap $L$, and parameters $\theta \in \R^d$.  

RLVR optimizes the expected value of a binary, possibly imperfect, \emph{verifier reward} $\rew : \A \times Q \to \{0,1\}$, which is provided by a verifier such as a test suite, an extraction rule, or an LLM judge. Our analysis focuses on the training dynamics of the plain policy-gradient update \citep{williams1992SimpleStatisticalGradientfollowing}
\begin{equation}
\label{eq:pg-step}
    \theta_{t+1} = \theta_t + \eta \nabla_{\theta} \E_{\prm \sim \operatorname{Unif}(Q), \cpl \sim \pi_{\theta_{t}}(\cdot \mid \prm)}[\rew(\cpl,\prm)].
\end{equation} 
In our experiments, we use a slightly simplified version of Dr.~GRPO \citep{liu2025understandingr1zeroliketrainingcritical}, a debiased variant of GRPO \citep{shao2024deepseekmathpushinglimitsmathematical}, whose expected update matches \cref{eq:pg-step} up to a constant factor (\cref{eq:grpo}).
Downstream task performance is determined by the \emph{oracle reward} $\ora : \A \times Q \to \{0,1\}$. 

Training starts from the base model's parameters $\theta_0$. We use the shorthand $\pi_t := \pi_{\theta_t}$, so that $\pi_0$ is the base policy. Similarly, we abbreviate the expectation of any function $f: \A \times Q \to \R$ of the completion $\cpl$ and the prompt $\prm$ at training step $t$ as
\begin{equation*}
    \E_t[f] := \E_{\prm \sim \operatorname{Unif}(Q), \cpl \sim \pi_t(\cdot \mid \prm)}[f(\cpl,\prm)],
    \qquad
    \E_t[f \mid \prm] := \E_{\cpl \sim \pi_t(\cdot \mid \prm)}[f(\cpl,\prm)].
\end{equation*}
Similarly, when taking gradients, we always read $\E_t[f]$ and $\E_t[f \mid \prm]$ as functions of the policy parameters $\theta_t$.
Then we can  write shorthands for relevant quantities such as the expected reward, prompt-conditional expected reward, and expected task performance at time $t$  as follows
\begin{equation}
\label{eq:training-quantities}
    \underbrace{\Vrate_t := \E_t[\rew]}_{\text{verifier acceptance rate}},
    \qquad
    \underbrace{\Vrate_t(\prm) :=\E_t[\rew\mid \prm]}_{\text{conditional acceptance rate}},
    \qquad
    \underbrace{\Urate_t := \E_t[\ora]}_{\text{accuracy}}.
\end{equation}
Informally, reward hacking means that the accuracy $\Urate_t$ stagnates or even decreases, while the verifier acceptance rate $\Vrate_t$ increases. Our goal is thus to predict the RLVR performance $\Urate_T$ after $T$ steps using a given verifier without actually running RLVR. This would help to identify verifiers that are likely to cause reward hacking, as well as screen candidate verifiers for downstream training.

A natural starting point for this is to characterize verifier errors: the reward and oracle disagree on false positives ($\rew=1$, $\ora=0$) and false negatives ($\rew=0$, $\ora=1$). At time $t$, they then induce the \emph{policy-weighted confusion matrix} $C_t(\rew) = (\E_t[\mathbf{1}\{\rew = i, \ora = j\}])_{i,j \in \{0,1\}}$, which is commonly summarized by the true-positive rate $\TPR_t = \frac{\E_t[\rew\ora]}{\E_t[\ora]}$, the false-positive rate $\FPR_t = \frac{\E_t[\rew(1-\ora)]}{\E_t[1-\ora]}$, as well as Youden's index $\Jidx_t = \TPR_t - \FPR_t$. The latter has indeed been proven to determine %
the success of RLVR for a restricted policy class under random verifier errors \citep{rad2026ratefaterlvvarepsilonrreinforcement}. 

However, note that policy gradient performs gradient ascent on the verifier acceptance rate, so for small step sizes, an RL update shifts probability mass from rejected completions to accepted ones (also see \cref{eq:pm-delta} later on), such that the confusion matrix $C_t(\rew)$ is not generally constant in time. %
We prove in the next section that indeed, \emph{no statistic} based on the initial policy's confusion matrix $C_0$ is, in general, sufficient to predict the final accuracy $U_T$. Correspondingly, the confusion matrix is insufficient to screen a set of verifiers for reward hacking. 
\section{Limits of confusion-matrix statistics}
\newcommand{\rewb}{\rew^{(1)}}
\newcommand{\Ub}{\Urate^{(1)}}
\newcommand{\Uc}{\Urate^{(2)}}
\newcommand{\rewc}{\rew^{(2)}}
\newcommand{\Vc}{\Vrate^{(c)}}
\newcommand{\Vb}{\Vrate^{(b)}}

In this section, we prove that even for log-linear policies, predicting performance purely based on confusion matrices is impossible. The proof sketch also gives intuition for how gradient information helps to predict this failure.

\subsection{Provable insufficiency for log-linear policies}
\label{subsec:provable-insuff}
To provide a clean exposition, we prove insufficiency for the class of log-linear policies. Fix a collection of \emph{prompt features} $\Phi := \{\Phi_q \in \mathbb{R}^{|\A| \times d} \mid q \in Q\}$ for some $d \in \mathbb{N}$. These define the \emph{log-linear policy class} $\Pi_\Phi = \{\{\pi_\theta(\, \cdot \mid q )\}_{q \in Q} \mid \theta \in \mathbb R^d\}$, where $\pi_\theta(\,\cdot \mid \prm) = \softmax(\Phi_\prm \theta)$. We call a log-linear policy class $\Pi_\Phi$ \emph{fully expressive}, if, for every collection of distributions $\{\mu(\, \cdot \mid \prm)\}_{\prm \in Q}$, with $\mu(a \mid q) > 0$ for all $q \in Q$ and $a \in \A$, there exists $\theta \in \mathbb{R}^d$ such that $\pi_\theta(\,\cdot\mid \prm)=\mu(\, \cdot\mid \prm)$ for all $\prm\in Q$.
The following proposition shows that, starting from the same initial policy, policy gradient with two verifiers that have identical confusion matrices can drive the accuracy to $1$ using one verifier and to $0$ using the other.

\newpage

\newcommand{\ind}[1]{{\mathbf{1}{\{#1\}}}}
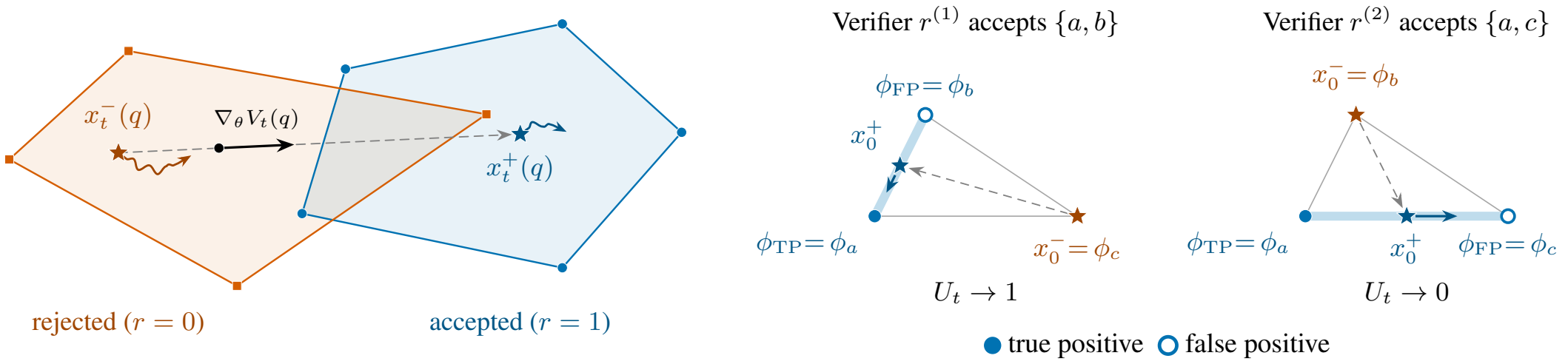
\begin{figure}[t]
    \sbox\hullpanel{\raisebox{\depth}{%
        \def\HullShowGradient{1}\def\HullScale{1.07}%
        \providecommand{\HullShowGradient}{0}%
\providecommand{\HullScale}{1}%
\providecommand{\HullShowBaryShift}{1}%
\providecommand{\HullStepSize}{.5}%
\providecommand{\HullBaryBend}{40}%
\providecommand{\HullBarySnake}{2.2mm}%
\begin{tikzpicture}[
 scale=\HullScale,
    x=1.2cm, y=1cm,
    font=\small,
    line cap=round, line join=round,
    hull/.style  = {line width=.6pt},
    feat/.style  = {inner sep=0pt, outer sep=0pt, draw=white, line width=.25pt},
    acc/.style   = {feat, circle,    fill=hfAcc, minimum size=\HFsize},
    rej/.style   = {feat, rectangle, fill=hfRej, minimum size={sqrt(pi)/2*\HFsize}},
    mean/.style  = {feat, star, star points=5, star point ratio=2.3, minimum size={2.1*\HFmeansize}},
    squiggle/.style = {decorate, decoration={snake, amplitude=.45mm,
                       segment length=\HullBarySnake, pre length=1.2mm, post length=1.8mm}},
    halo/.style  = {fill=white, fill opacity=.8, text opacity=1, inner sep=.6pt, rounded corners=.8pt},
  ]
  \definecolor{hfAcc}{HTML}{0072B2}%
  \definecolor{hfRej}{HTML}{D55E00}%
  \colorlet{hfAccDk}{hfAcc!75!black}%
  \colorlet{hfRejDk}{hfRej!75!black}%
  \colorlet{hfAccFill}{hfAcc!9}%
  \colorlet{hfRejFill}{hfRej!9}%
  \colorlet{hfBothFill}{hfAcc!50!hfRej!18}%
  \def\HFaccData{a1/3.30/2.80/.04, a2/5.30/3.30/.07, a3/6.40/2.10/.05,
                 a4/5.30/0.60/.06, a5/2.90/1.20/.03}%
  \def\HFrejData{b1/0.20/1.80/.35, b2/1.30/3.00/.20, b3/4.60/2.30/.05,
                 b4/2.30/0.40/.15}%
  \def\HFaccHull{(a4) -- (a5) -- (a1) -- (a2) -- (a3) -- cycle}%
  \def\HFrejHull{(b4) -- (b1) -- (b2) -- (b3) -- cycle}%
  \def\HFsize{3.4pt}%
  \def\HFmeansize{\HFsize}%
  \def\HFmean#1#2#3{%
    \gdef\HFm{0}\gdef\HFsx{0}\gdef\HFsy{0}%
    \foreach \n/\px/\py/\pr in #1 {%
      \coordinate (\n) at (\px,\py);%
      \pgfmathsetmacro\HFtmp{\HFm+\pr}\global\let\HFm\HFtmp
      \pgfmathsetmacro\HFtmp{\HFsx+\pr*\px}\global\let\HFsx\HFtmp
      \pgfmathsetmacro\HFtmp{\HFsy+\pr*\py}\global\let\HFsy\HFtmp
    }%
    \coordinate (#2) at ({\HFsx/\HFm},{\HFsy/\HFm});%
    \let#3\HFm
  }%
  \HFmean{\HFaccData}{xplus}{\HFmassAcc}%
  \pgfmathsetmacro\HFaccX{\HFsx/\HFm}\pgfmathsetmacro\HFaccY{\HFsy/\HFm}%
  \HFmean{\HFrejData}{xminus}{\HFmassRej}%
  \pgfmathsetmacro\HFrejX{\HFsx/\HFm}\pgfmathsetmacro\HFrejY{\HFsy/\HFm}%
  \pgfmathsetmacro\HFZ{\HFmassAcc+\HFmassRej}%
  \pgfmathsetmacro\HFV{\HFmassAcc/\HFZ}%
  \pgfmathsetmacro\HFgx{\HFV*(1-\HFV)*(\HFaccX-\HFrejX)}%
  \pgfmathsetmacro\HFgy{\HFV*(1-\HFV)*(\HFaccY-\HFrejY)}%
  \def\HFtiltmean#1#2#3#4{%
    \gdef\HFm{0}\gdef\HFsx{0}\gdef\HFsy{0}%
    \foreach \n/\px/\py/\pr in #1 {%
      \pgfmathsetmacro\HFw{\pr*exp(\HullStepSize*(\HFgx*(\px-#2)+\HFgy*(\py-#3)))}%
      \pgfmathsetmacro\HFtmp{\HFm+\HFw}\global\let\HFm\HFtmp
      \pgfmathsetmacro\HFtmp{\HFsx+\HFw*\px}\global\let\HFsx\HFtmp
      \pgfmathsetmacro\HFtmp{\HFsy+\HFw*\py}\global\let\HFsy\HFtmp
    }%
    \coordinate (#4) at ({\HFsx/\HFm},{\HFsy/\HFm});%
    \typeout{#4: (\HFsx/\HFm, \HFsy/\HFm)}%
  }%
  \HFtiltmean{\HFaccData}{\HFaccX}{\HFaccY}{xplusNext}%
  \HFtiltmean{\HFrejData}{\HFrejX}{\HFrejY}{xminusNext}%
  \fill[hfAccFill] \HFaccHull;
  \fill[hfRejFill] \HFrejHull;
  \begin{scope}
    \clip \HFaccHull;
    \fill[hfBothFill] \HFrejHull;
  \end{scope}
  \draw[hull, hfAcc] \HFaccHull;
  \draw[hull, hfRej] \HFrejHull;
  \ifnum\HullShowGradient=1\relax
    \coordinate (O) at ($(xminus)!\HFV!(xplus)$);
    \draw[gray, densely dashed, line width=.45pt,
          -{Stealth[length=1.8mm, width=1.3mm]}, shorten >=2.8pt] (xminus) -- (xplus);
    \draw[-{Stealth[length=2.1mm, width=1.6mm]}, line width=.8pt]
      (O) -- ($(O)!\HFV!(xplus)$) coordinate[midway] (gradmid);
    \node[feat, circle, fill=black, minimum size=\HFmeansize] at (O) {};   %
  \fi
  \foreach \n/\px/\py/\pr in \HFaccData {\node[acc] at (\n) {};}%
  \foreach \n/\px/\py/\pr in \HFrejData {\node[rej] at (\n) {};}%
  \ifnum\HullShowBaryShift=1\relax
    \draw[hfAccDk, line width=.7pt, shorten <=2.2pt, squiggle,
          -{Stealth[length=1.6mm, width=1.2mm]}] (xplus)  to[bend left=\HullBaryBend]  (xplusNext);
    \draw[hfRejDk, line width=.7pt, shorten <=2.2pt, squiggle,
          -{Stealth[length=1.6mm, width=1.2mm]}] (xminus) to[bend right=\HullBaryBend] (xminusNext);
  \fi
  \node[mean, fill=hfAccDk, label={[text=hfAccDk, label distance=.4mm]below:{$x^+_t(q)$}}]      at (xplus)  {};
  \node[mean, fill=hfRejDk, label={[text=hfRejDk, label distance=.3mm]above:{$x^-_t(q)$}}]      at (xminus) {};
  \coordinate (labelrow) at ($(current bounding box.south) + (0,-1.2mm)$);
  \node[text=hfAccDk, anchor=north] at (xplus  |- labelrow) {accepted ($r = 1$)};
  \node[text=hfRejDk, anchor=north] at (xminus |- labelrow) {rejected ($r = 0$)};
  \ifnum\HullShowGradient=1\relax
    \node[font=\scriptsize, above=2.2pt] at (gradmid) {$\nabla_\theta V_t(q)$};
  \fi
\end{tikzpicture}%
}}%
\begin{lrbox}{\kappapanel}
    \begin{tikzpicture}[
        scale=0.6,
        every node/.style={font=\small},
        every label/.style={font=\small},
        pt/.style ={inner sep=0pt, outer sep=0pt, minimum size=4.4pt},
        tp/.style ={pt, circle, fill=hfAcc, draw=white, line width=.25pt},
        fp/.style ={pt, circle, fill=white, draw=hfAcc, line width=.9pt},
        neg/.style={pt, rectangle, fill=hfRej, draw=white, line width=.25pt,
                    minimum size={sqrt(pi)/2*4.4pt}},
        bary/.style ={star, star points=5, star point ratio=2.3, inner sep=0pt, outer sep=.6pt, minimum size=7pt, fill=hfAccDk, draw=white, line width=.25pt},
        rbary/.style={bary, fill=hfRejDk},
        drift/.style={hfAccDk, line width=.8pt, -{Stealth[length=1.8mm, width=1.4mm]}},
        gradline/.style={gray, densely dashed, line width=.45pt, shorten <=3pt, shorten >=3pt,
                         -{Stealth[length=1.8mm, width=1.3mm]}},  %
        acclabel/.style={text=hfAccDk},
        rejlabel/.style={text=hfRejDk},
    ]
        \definecolor{hfAcc}{HTML}{0072B2}%
        \definecolor{hfRej}{HTML}{D55E00}%
        \colorlet{hfAccDk}{hfAcc!75!black}%
        \colorlet{hfRejDk}{hfRej!75!black}%
        \begin{scope}[local bounding box=T1]
            \coordinate (TP) at (0,0);
            \coordinate (FP) at (1,2);
            \coordinate (N)  at (4,0);
            \coordinate (C1) at (2,0);   %
            \draw[gray!70] (TP) -- (N) -- (FP);
                        \draw[hfAcc!25, line width=3pt] (TP) -- (FP);
            \draw[gradline] (N) -- ($(TP)!.5!(FP)$);   %
            \node[tp,  label={[acclabel]below left:{$\phi_{\TP}{=}\,\phi_{a}$}}] at (TP) {};
            \node[fp,  label={[acclabel]above:{$\phi_{\FP}{=}\,\phi_{b}$}}]      at (FP) {};
            \node[rbary, label={[rejlabel]below:{$x_0^-{=}\,\phi_{c}$}}] at (N) {};
            \node[bary, label={[acclabel]above left:{$x_0^+$}}] (xp) at ($(TP)!.5!(FP)$) {};
            \draw[drift] (xp) -- ($(xp)!.6cm!(TP)$);   %
        \end{scope}
        \begin{scope}[shift={(8.5,0)}, local bounding box=T2]
            \coordinate (TP) at (0,0);
            \coordinate (FP) at (4,0);
            \coordinate (N)  at (1,2);
            \coordinate (C2) at (2,0);   %
            \draw[gray!70] (TP) -- (N) -- (FP);
                        \draw[hfAcc!25, line width=3pt] (TP) -- (FP);
            \draw[gradline] (N) -- ($(TP)!.5!(FP)$);   %
            \node[tp,  label={[acclabel]below left:{$\phi_{\TP}{=}\,\phi_{a}$}}]  at (TP) {};
            \node[fp,  label={[acclabel]below:{$\phi_{\FP}{=}\,\phi_{c}$}}] at (FP) {};
            \node[rbary, label={[rejlabel]above:{$x_0^-{=}\,\phi_{b}$}}] at (N) {};
            \node[bary, label={[acclabel] below:{$x_0^+$}}] (xp) at ($(TP)!.5!(FP)$) {};
            \draw[drift] (xp) -- ($(xp)!1cm!(FP)$);   %
        \end{scope}
        \coordinate (top) at (current bounding box.north);
        \coordinate (bot) at (current bounding box.south);
        \node[anchor=south, inner sep=1pt, yshift=3pt] at (C1 |- top) {Verifier $\rewb$ accepts $\{a,b\}$};
        \node[anchor=south, inner sep=1pt, yshift=3pt] at (C2 |- top) {Verifier $\rewc$ accepts $\{a,c\}$};
        \node[anchor=north, inner sep=1pt, yshift=-2pt] at (C1 |- bot)
            {$U_t \to 1$};
        \node[anchor=north, inner sep=1pt, yshift=-2pt] at (C2 |- bot)
            {$U_t \to 0$};
    \end{tikzpicture}
    \end{lrbox}%
    \sbox\kappalegend{\raisebox{\depth}{\scriptsize
        \definecolor{hfAcc}{HTML}{0072B2}\definecolor{hfRej}{HTML}{D55E00}%
        \begin{tabular}{@{}l@{\hspace{0.5em}}l@{}}
        \tikz[baseline=-0.55ex]\node[circle, inner sep=0pt, minimum size=4.4pt, fill=hfAcc]{};~true positive &
        \tikz[baseline=-0.55ex]\node[circle, inner sep=0pt, minimum size=4.4pt, fill=white, draw=hfAcc, line width=.9pt]{};~false positive
        \end{tabular}}}%
    \setlength\panelGap{1.5em}%
    \setlength\panelH{\dimexpr\wd\hullpanel+\wd\kappapanel\relax}%
    \setlength\panelWa{\dimexpr(\linewidth-\panelGap)*\wd\hullpanel/\panelH\relax}%
    \setlength\panelWb{\dimexpr\linewidth-\panelGap-\panelWa\relax}%
    \setlength\panelHa{\dimexpr\ht\hullpanel*\panelWa/\wd\hullpanel\relax}%
    \setlength\panelH{\dimexpr\ht\kappapanel*\panelWb/\wd\kappapanel+3pt+\ht\kappalegend\relax}%
    \ifdim\panelHa>\panelH \setlength\panelL{\panelHa}\else\setlength\panelL{\panelH}\fi%
    \typeout{[hull/kappa figure] both panels scaled to \the\numexpr100*\panelWa/\wd\hullpanel\relax\space percent}%
    \begin{subfigure}[t]{\panelWa}
        \vbox to\panelL{\vss\hbox{\resizebox{\panelWa}{!}{\usebox\hullpanel}}\vss}
        \caption{Geometry of policy gradient update}
        \label{fig:hull-means}
    \end{subfigure}%
    \hspace{\panelGap}%
    \begin{subfigure}[t]{\panelWb}
        \vbox to\panelL{\vss\hbox{\resizebox{\panelWb}{!}{\usebox\kappapanel}}\kern3pt
              \hbox to\panelWb{\hss\usebox\kappalegend\hss}\vss}
        \caption{Same confusion matrix, opposite outcomes.}
        \label{fig:kappa-two-cases}
    \end{subfigure}
    \caption{%
    \textbf{(a)} Gradient features of accepted (circles) and rejected (squares) completions, with their policy-weighted barycenters $x_t^\pm(q)$ (stars), for a fixed $q$. The black arrow 
    $\nabla_\theta V_t(q)$ is proportional to $q$'s contribution to the update $\Delta \theta_t$
    (\cref{eq:pm-delta}). Curved arrows show barycenters moving within their hulls as the policy reweights completions.
    \textbf{(b)} 
    Completions $a,b,c$ with $\theta_0=0$, oracle $\ora= \ind{a}$, and verifiers $\rewb = \ind{a,b}$ and $\rewc = \ind{a,c}$. Thus, $a$ is the $\TP$ for both, while $b$ is an $\FP$ under $\rewb$ but rejected under $\rewc$, and vice versa for $c$, so the initial confusion matrices coincide. %
    Yet the initial update direction $x^+_0 - x_0^-$ (dashed arrow in $\phi$-coordinates) favors the $\TP$ under $\rewb$ but the $\FP$ under $\rewc$, moving $x_t^+$ along the shaded convex hull of accepted features (solid arrows).%
    }
\end{figure}
\begin{proposition}
\label{prop:zeroth-order-insufficient}
For every finite nonempty prompt set $Q$ and completion set $\mathcal A$ with $|\mathcal A|\geq 4$, there exist a fully expressive log-linear policy class, an oracle $\ora$, and two verifiers $\rewb,\rewc$ such that, for every $u,j\in(1/2,1)$, there is a  common initialization $\theta_0$ with 
\begin{equation*}
    \Urate_0=u,\qquad C_0(\rewb)=C_0(\rewc),\qquad \Jidx_0(\rewb)=\Jidx_0(\rewc) = j
\end{equation*}
and the following property holds: For $k\in\{1,2\}$, let $\Urate_t^{(k)}$ denote the
accuracy (\cref{eq:training-quantities}) of the iterates obtained by running exact
policy gradient (\cref{eq:pg-step}) from $\theta_0$ with an arbitrary fixed step size $\eta>0$ on $\rew^{(k)}$. Then, 
\begin{equation*}
    \Ub_t\to 1,
    \qquad
\Uc_t\to 0 \qquad \text{as } t \to \infty.
\end{equation*}
\end{proposition}

The full proof can be found in \Cref{app:zeroth-order-insufficient}. Before we provide intuition for this failure mode in \cref{subsec:proof-intuition}, we point out two facts about policy gradient updates.

First, to prove convergence of the policy gradient updates to points with certain accuracy, a key quantity to control is the direction of the policy update. 
For a completion $\cpl$ and a prompt $\prm$, we write $x_t(\cpl,\prm) := \nabla_\theta \log \pi_t(\cpl \mid \prm)$, which is the \emph{gradient feature vector}. Correspondingly, $x^+_t(\prm) := \frac{\E_t[\rew \, x_t \mid \prm]}{\Vrate_t(\prm)}$ and $ x^-_t(\prm) := \frac{\E_t[(1-\rew) \, x_t \mid \prm]}{1- \Vrate_t(\prm)}$ are the $\pi_t$-weighted means of the gradient features of accepted and rejected completions,
respectively, and geometrically lie in the convex hulls of these gradient features (\cref{fig:hull-means}).
Then, for any differentiable policy whose conditional acceptance rates satisfy $0 < \Vrate_t(\prm) < 1$ for all $\prm \in Q$, the update $\Delta \theta_t := \theta_{t+1} - \theta_t$ can be written as
\begin{equation}
\label{eq:pm-delta}
    \Delta \theta_t
    = \eta \nabla_{\theta} V_t = \eta \E_{\prm}[ \Vrate_t(\prm)(1 - \Vrate_t(\prm))
        (x_t^{+}(\prm) - x_t^{-}(\prm))].
\end{equation}
Hence, the parameter update %
is in the direction of a weighted average of $x_t^+-x_t^-$ over prompts.
We call the inner products $\langle x_t(\cpl, \prm), x_t(\cpl', \prm')\rangle$ the \emph{gradient geometry}. Note that, to first order, $\Delta \theta_t$ changes $\log \pi_t(\cpl \mid \prm)$ by $\langle x_t(\cpl,\prm), \Delta \theta_t \rangle$, where $\Delta \theta_t$ is itself a combination of the gradient features. Thus, the gradient geometry determines how the update affects each completion.
 
Second, for a general policy, the direction $x_t^+(q)-x_t^-(q)$ changes both as the policy reweights completions (which moves $x_t^\pm$ within the convex hulls of the respective gradient features) and as the gradient features $x_t(c,q)$ themselves (the points spanning the convex hulls) move. 
For log-linear policies with fixed prompt features, we have $x_t(\cpl,\prm) = \phi(\cpl,\prm) - \E_t[\phi \mid \prm]$, where $\phi(\cpl,\prm)$ is the $\cpl$-th row of $\Phi_\prm$.
Thus, within a fixed $\prm$, the differences $x_t(\cpl,\prm)-x_t(\cpl',\prm) = \phi(\cpl,\prm)-\phi(\cpl',\prm)$ between gradient features %
stay constant across iterations,
so that for analyzing the trajectory %
we only need to track the relative locations of $x_t^\pm(\prm)$ within the convex hulls, and we can explicitly write
\begin{equation}
\label{eq:feature-update}
    x_t^+(\prm)-x_t^-(\prm)
    = \frac{\E_t[\rew \ \phi \mid \prm]}{\Vrate_t(\prm)}-\frac{\E_t[ (1-\rew) \ \phi \mid \prm]}{1 - \Vrate_t(\prm)}. 
\end{equation}

\subsection{Proof intuition and helpfulness of gradients} 
\label{subsec:proof-intuition}
We provide a simplified example based on ideas from the full proof of \cref{prop:zeroth-order-insufficient} in \cref{app:zeroth-order-insufficient}. Consider a fixed prompt, $|\A| = 3$ possible completions, and the log-linear policy $\pi_\theta = \softmax(\Phi \theta)$. 
To see how verifiers with identical confusion matrices can cause different optimization outcomes, we will compare the trajectories of policies using two different verifiers 
that both incur %
one true positive $\TP$, one false positive $\FP$, and a rejected completion $\N$. Consider the trajectory of one such verifier and denote the log-odds by $\ell_t := \log \frac{\pi_t(\TP)}{\pi_t(\FP)}$. If $\Delta \ell_t >0 $, then the relative mass on the true positive %
$\frac{\pi_t(\TP)}{\pi_t(\TP) + \pi_t(\FP)}$ increases, moving $x_t^+$ closer to the true positive. Further, note that by definition of $\pi_t$ being a log-linear policy, we have $\Delta \ell_t = \langle \phi_{\TP}-\phi_{\FP}, \Delta \theta_t \rangle$. Now, suppose that at initialization %
$\Delta \theta_0 \propto x_0^+ - x_0^-$ has positive inner product with $\phi_{\TP}-\phi_{\FP}$, as for verifier $\rewb$ in \cref{fig:kappa-two-cases}. Then $\Delta\ell_0>0$, and the resulting movement of $x^+_t$ makes this alignment even more positive. This self-reinforcing effect drives $\ell_t\to\infty$.
Since the verifier acceptance rate $V_t\to 1$ in the construction, it follows that $\pi_t(\TP)\to1$ and hence the accuracy $U_t\to1$.\footnote{The full proof shows
that $\sum_t\eta V_t(1-V_t)=\infty$, such that the sum of log-odd
increments diverges.} A negative alignment produces
the symmetric feedback toward $\FP$, yielding $U_t\to0$. In this example, Youden's index is $\Jidx_0 = 1/2$, but the full proof extends the construction to any $\Jidx_0 \in (1/2,1)$ by adding a fourth completion.

\cref{prop:zeroth-order-insufficient} emphasizes the fundamental limitation of confusion-matrix statistics. They only record how much probability mass lies in each error class. The proof intuition illustrates how verifiers with the same error rates can lead to vastly different policy updates, trajectories and final accuracies. First-order information can additionally capture interactions between the labels and gradient updates, allowing us to understand how reinforcing a completion affects other completions. 
For log-linear policies, gradient information is sufficient to fully trace the trajectory and mitigate such ambiguity. This insight motivates us to investigate whether empirically, gradient information can help to predict performance of RLVR for complex policy classes such as LLMs. For this purpose, we introduce 
a simple gradient-based prediction method that approximates arbitrary policies by a log-linear model.

\section{Gradient-based simulation}
\label{sec:frozen-kernel}
Confusion-matrix statistics discard how verifier labels interact with gradient geometry.
Earlier, in \cref{subsec:provable-insuff},
we noted that for general policies, the parameter update direction $x_t^+ - x_t^-$ can change in two ways: first, the policy reweights completions, and second, the gradient features $x_t(\cpl,\prm)$ themselves change. For log-linear policies, by \cref{eq:feature-update}, only the former matters, which allows for cheap computation of their training trajectory. %
To predict post-RLVR performance, we hence approximate the LLM policy $\pi_\theta$
by a log-linear model $p_\theta$ %
whose features are fixed to the gradient features of the base policy $\pi_0$.
These gradient features %
are computed only once and can be reused across verifiers.

\paragraph{Completion bank and log-linear model.} 
For each prompt $\prm$, we independently sample $M$ completions $\cpl_{q,1},\dots,\cpl_{q,M} \sim \pi_0(\,\cdot\mid \prm)$ forming a \textit{bank} of completions. We then compute the base gradient features $x_0(\cpl_{q,m},\prm)$ for all completions $\cpl_{q,m}$ in the bank.
Let $X_{\prm}\in\R^{M\times d}$ be the matrix whose $m$-th row is $x_{q,m}^{\top} := x_0(c_{q,m},q)^{\top}$. We approximate the policy $\pi_{\theta}$ around the base model's parameters $\theta_0$ by the log-linear model
\begin{equation}
\label{eq:frozen-bank-policy}
    p_\theta(\, \cdot\mid \prm) := \softmax(X_{\prm}(\theta - \theta_0)),
    \qquad
    \theta\in\R^d.
\end{equation}
Note that the support of the policy $p_\theta$ is limited to completions $\cpl_{q,m}$ from the bank. Because the bank is sampled from $\pi_0$, uniform averages over its elements provide Monte Carlo estimates of base-policy expectations. In particular, $p_0 := p_{\theta_0}$ is uniform over the bank, so its acceptance rate approximates that of the base model. Additionally, $p_0$ preserves the base policy's first-order log-odds geometry on the bank. More concretely, for any two sampled completions $\cpl_{q,m}$ and $\cpl_{q,n}$ of the same prompt,
\begin{equation}
\label{eq:tangent-match}
    \nabla_\theta
    \log\frac{p_0(\cpl_{q,m}\mid \prm)} {p_0(\cpl_{q,n}\mid \prm)}= x_{q,m}-x_{q,n} =
    \nabla_\theta
    \log\frac{\pi_0(\cpl_{q,m}\mid \prm)}
              {\pi_0(\cpl_{q,n}\mid \prm)}.
\end{equation}

Therefore, to first order in $\theta - \theta_0$, the log-linear approximation $p_\theta$ reproduces how the log-odds between bank completions change under $\pi_\theta$. We thus expect the policy-gradient dynamics of $p_\theta$ to approximate those of $\pi_\theta$ on the bank near $\theta_0$.

\paragraph{Simulation.}
We use the short-hand notation $X := [X_\prm]_{\prm \in Q}$ and $\rew_{q,m}:= \rew(\cpl_{q,m}, \prm)$ for a fixed verifier $\rew$.
We consider exact policy-gradient updates on the empirical log-linear policy:
\begin{equation*}
    \theta_{t+1} =
    \theta_t + \frac{\eta_{\textrm{sim}}}{|Q|} X^\top g_t,
\end{equation*}
where $g_t(\prm,m):= p_t(\cpl_{q,m} \mid \prm) (\rew_{q,m}-\widehat \Vrate_t(\prm))$ and $\widehat \Vrate_t(\prm) := \sum_{m = 1}^M p_t(\cpl_{q,m} \mid \prm) \rew_{q,m}$ is the mass on accepted completions for prompt $\prm$ at time $t$. Each update $X^\top g_t$ is a weighted sum of the rows of $X$, with one weight per bank completion. Hence $\theta_t-\theta_0=X^\top w_t$, where the weights $w_t$ start at $w_0=0$ and follow
\begin{equation}
\label{eq:sim-rec}
  w_{t+1}=w_t+ \frac{\eta_{\mathrm{sim}}}{|Q|}g_t.
\end{equation}Therefore $p_t(\,\cdot \mid \prm) =\softmax([X X^\top w_t]_\prm)$.
The Gram matrix $K = X X^\top$ is the empirical tangent kernel of the base LLM on the bank. Its cross-prompt entries describe how an update induced by one prompt changes the logits of completions for another prompt. 
To reduce memory use, we apply CountSketch to the gradients \citep{charikarFindingFrequentItems} before constructing $X$. Further details are given in \cref{app:proj-dim}.

\paragraph{Verifier prediction.}
For a verifier $\rew$, we run the simulation by repeated log-linear policy-gradient updates as in \cref{eq:sim-rec}. Note that the simulation only uses the Gram matrix $K$ that is computed once and shared by all verifiers, and the verifier's labels on the bank.
We then compute the accuracy of $p_T^{(\rew)}$---the simulated policy at time $T$---on the bank to predict the accuracy of the RLVR training run. For that we collect
oracle labels $\ora_{q,m}$ to obtain the \emph{predicted accuracy} 
\begin{equation}
\widehat \Urate_T^{(\rew)} := \frac{1}{|Q|}\sum_{\prm \in Q}\sum_{m = 1}^M p_T^{(\rew)}(\cpl_{q,m} \mid \prm)\ora_{q,m}.\label{eq:sim}
\end{equation}
Given a pool of verifiers $\{\rew_1, \dots, \rew_R\}$, we can then use %
$\widehat \Urate_T^{(\rew)}$ to obtain a ranking without paying for $R$ real training runs. 
As analyzed in \Cref{app:labels}, the predicted accuracy, and therefore the ranking, %
can be estimated by importance sampling with a subsample of labels $\ora_{q,m}$.
With $10\%$ of the labels that a single RLVR run with the ground-truth verifier uses, our predictions' rank correlations stay within about 0.05 of those with all labels (median over label draws).

\paragraph{Scope of the approximation.} 
The empirical log-linear model differs from full RLVR training in three ways. First, \cref{eq:tangent-match} only holds exactly at $\theta_0$, whereas the gradient features and the Gram matrix $K$ drift in real training. Second, $p_t$ only redistributes its mass on the finite bank that was sampled from the base model, and cannot represent policies that leave the bank's support.  Third, each \emph{simulation step} applies the exact expected update over all prompts and a fixed set of completions from the base model, whereas a \emph{training step} samples a new batch of prompts and a group of completions for each prompt at every step.

\section{Experiments on LLMs}
In this section, we provide evidence that accounting for the policy's gradient geometry can improve predictions of post-RLVR performance, compared to using confusion-matrix statistics. 
To assess how well different predictors rank candidate verifiers, we focus on the Spearman correlation between their predictions and post-RLVR accuracy, across a fixed set of verifiers. 

\paragraph{Models, tasks, and verifiers.}
We focus on LLM judges as practically important examples of verifiers with imperfect rewards and assess them on five model-task pairs: Qwen2.5-1.5B, Qwen2.5-7B and Llama-3.1-8B on the MATH dataset \citep{hendrycksmath2021}, and Qwen2.5-Coder-1.5B and Qwen2.5-Coder-7B on MBPP \citep{austin2021programsynthesislargelanguage}. 
In general, we are interested in the setting where ground truth verifiers are hard to come by. However, for valid evaluation of our predictions, we rely on datasets like these where we, in fact, have explicit oracle verifiers: symbolic answer equivalence via \texttt{math\_verify}, and the MBPP+ unit tests \citep{liu2023codegeneratedchatgptreally} (see \cref{app:oracle}). 

We use $1024$ prompts on MATH and $377$ prompts on MBPP for both training and bank construction. To construct the bank, we sample $512$ completions/prompt for Qwen2.5-7B/MATH and Qwen2.5-Coder-7B/MBPP+, and $256$ completions/prompt for the remaining three model-task pairs (see \cref{app:smaller-bank} for ablations on bank size). We use LLM judge verifiers prompted to directly produce a binary yes/no verdict. They accept whenever the normalized probability of the judge to return the \textsc{yes} token, $P(\textsc{yes})/[P(\textsc{yes})+P(\textsc{no})]$,
exceeds a threshold $\tau$. Overall, our experiments involve $7$ judge models (0.5B-12B) with $3$ prompt templates each, and a range of $6$ acceptance thresholds $\tau$. We run RLVR for the full pool of these $126$ verifiers on MATH for Qwen2.5-7B and Qwen2.5-1.5B. On the remaining three model-task pairs, we use a randomly sampled threshold for each model-prompt combination giving $21$ judges ($3$ prompt templates $\times$ $7$ models). %
More details on the judge models and prompts are provided in \cref{app:judges}.

\paragraph{RLVR training.}
We use Dr. GRPO \citep{liu2025understandingr1zeroliketrainingcritical}, a debiased variant of group relative policy optimization (GRPO) \citep{shao2024deepseekmathpushinglimitsmathematical}. For a prompt $\prm$, let $\cpl_1,\dots,\cpl_G \sim \pi_\theta(\, \cdot \mid \prm)$ be a sampled group with rewards $\rew_i := \rew(\cpl_i,\prm)$ and group mean $\bar \rew$. We omit importance sampling and KL penalization and instead use the simplified update rule
\begin{equation}
\label{eq:grpo}
    \theta^{\mathrm{Dr.}}_{t+1} = \theta^{\mathrm{Dr.}}_t + \frac{\eta}{G} \sum_{i=1}^G \frac{(\rew_i - \bar \rew)}{L}
      \nabla_\theta \log \pi_\theta(\cpl_i \mid \prm),
\end{equation}
Up to a factor of $\frac{1}{L}(1 - \frac{1}{G})$, this is an unbiased estimator of the policy-gradient step in \cref{eq:pg-step}. We account for this correction factor in the simulation by setting $\eta_{\mathrm{sim}} = \tfrac{\eta(G-1)}{LG}$. 
Following \citet{mukherjee2026WeNeedAdam} we use SGD, and fix the learning rate to $\eta = 0.1$. For more details, see \cref{app:training}.

\paragraph{Evaluation.}
Using the oracle verifiers on MATH/MBPP, we can evaluate post-RLVR accuracy.
On MATH, we estimate accuracy using $8$ completions on a fixed subset of $128$ training prompts. The same prompts are used across all training runs, 
keeping prompt difficulty constant across runs.
Note that these prompts are training prompts, so we measure accuracy on the training distribution and do not study generalization to unseen prompts. 
On MBPP the outcome is measured by grading all rollouts from the final training step ($24$ prompts $\times$ $8$ completions). We compute the confusion-matrix statistics on the same bank used for simulation. 

\begin{figure}[t]
  \centering
  \includegraphics{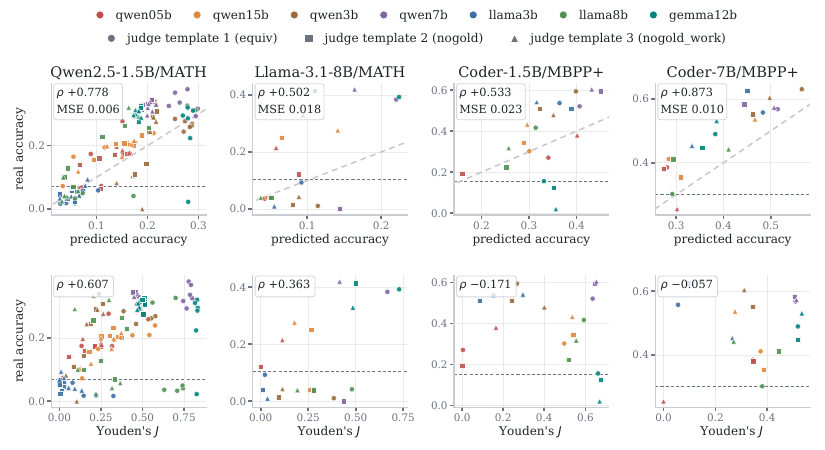}
  \caption{
  Predicted against real accuracy on four model-task pairs (columns), for the simulation's prediction $\widehat{U}_T$ (top row) and for Youden's $J$ (bottom row).
 Each point is one verifier, and its color and shape identify the judge model and template. The horizontal line marks the base model's accuracy $\Urate_0$, and the dashed diagonal marks equal predicted and real accuracy. Each panel prints the Spearman correlation $\rho$ with the real accuracy. Results for Qwen2.5-7B/MATH are shown in \cref{fig:patch}.}
  \label{fig:predictions}
\end{figure}

\paragraph{Ranking LLM-judge verifiers.}
\label{subsec:ranking}
We evaluate the predicted accuracy $\widehat{U}_T$ against final accuracy after RLVR (\cref{tab:main,fig:bars}). Our predicted accuracy $\widehat{U}_T$ attains a mean rank correlation of $0.616$, compared with $0.276$ for Youden's $J$, and $0.442$ for precision, respectively, and exceeds both on four of five pairs. Qwen2.5-7B on MATH is the exception, with simulation/post-RL rank correlation dropping to $0.394$ (\cref{fig:patch} second plot). 
For the other four settings, %
\cref{fig:predictions} shows $J$ and our prediction $\widehat{U}_T$ against post-RLVR accuracy. 

\Cref{app:uncertainty} measures how much the outcome of RLVR changes with the training seed by running RLVR with all 21 Qwen2.5-Coder-1.5B verifiers on nine further data seeds. We find that, averaged over ten seeds in this setting, $\widehat{U}_T$ remains far ahead of Youden's $\Jidx$ (mean rank correlation $0.45$ against $-0.01$), but cannot be distinguished from precision ($0.43$), with standard errors of at most $0.04$ for these three. Additionally, as verifiers that share a judge model can have correlated errors, we do cluster bootstrapping to obtain uncertainty intervals for mean differences between our predictions and the baselines over the five pairs (\cref{app:uncertainty}).

\paragraph{Early stopping.}
\label{subsec:early-stopping}
As our simulation produces a full trajectory of performance estimates $\widehat{U}^{(\rew)}_t$ rather than just an estimate $\widehat{U}^{(\rew)}_T$ for the final time step $T$, we can, in principle, use earlier estimates to predict final RLVR performance. Perhaps surprisingly, this produces stronger results: Reading out the simulation results $\widehat{U}^{(\rew)}_{20}$ at step $20$\footnote{Step 20 was chosen after the fact, not fixed in advance. \Cref{app:entropy} additionally reports held-out choices of the readout-step.} yields an average rank correlation of $0.708$, while using each verifier's peak $\max_t \widehat\Urate_t^{(\rew)}$ yields $0.692$, both substantially above the $0.616$ achieved by the full simulation. These gains are largely driven by a stark improvement for Qwen2.5-7B/MATH, the only setting in which the endpoint $\widehat{U}_T$ underperformed Youden's $J$. This is consistent with the intuition that the frozen kernel is only a local approximation around $\theta_0$, and errors can accumulate along the simulation trajectory. Another potential explanation for the stronger performance of early readouts is that later simulated policies $p_t(\,\cdot \mid q)$ often become dominated by a small number of completions in the bank. For example, for Qwen2.5-7B on MATH, the simulated policy effectively puts its mass on $226$ of the $512$ completions per prompt at step $20$, but on only $2.7$ at step $300$ (perplexity, median over verifiers, \cref{tab:entropy}). Therefore, the predicted accuracy rests on the labels of very few completions per prompt, so an error in the simulation's choice of completions has a large effect on prediction.  %
Next, we investigate to what extent the predictions actually rely on the full kernel $K$.
\paragraph{Relevance of gradient geometry.}
Since the simulation differs from confusion matrix statistics in many ways, we want to isolate how important gradient geometry is for improving prediction.
\Cref{app:controls} shows that the improvements in prediction indeed come from accounting for gradient geometry.
For example, shuffling the gradients among the completions of each prompt, keeping only the within-prompt entries of $K$%
, or replacing it by the identity %
lowers the mean correlation at the peak from $0.69$ to at most $0.44$, and using only a single simulation step gives $0.18$. The simulation might also benefit 
from treating the prompts separately. We therefore also compare to \emph{per-prompt precision} (the precision within each prompt, averaged over the prompts). It is the strongest among the verdict-only statistics we compare, but its mean correlation of $0.51$ stays below the endpoint ($0.62$) and the peak ($0.69$), although it exceeds both on Qwen2.5-Coder-1.5B.

\section{Discussion}

\subsection{Limitations of the simulation and future work}
\label{sec:approximation-limits}
Even though we demonstrate that our simple gradient-based simulation can improve predictions upon confusion-matrix statistics, the Spearman correlations are far from perfect. We investigate two sources of error whose mitigation provides promising directions towards better simulation accuracy in future work: The finite sample bank and drift in the gradient geometry during RLVR.

\paragraph{Finite bank.}
As the completion bank used by our simulation is drawn from the base policy, it may fail to cover completions that are initially rare but become more likely during RLVR. 
To investigate the impact of completion coverage %
on simulation quality, we replace the original bank (with completions from the base model) with a \emph{patched bank}: 
For each prompt, we sample a completion from a late-stage RLVR policy (trained with the corresponding verifier) and use it to replace a random completion in the original bank with the same ground-truth label. 
We then compute the gradients of the base model on the patched bank and use it to simulate RLVR training on Qwen2.5-7B/MATH. 
Note that because the patched bank contains completions from the evaluated run, this is a post-hoc diagnostic rather than a prediction.

\begin{figure}[t]
  \centering
  \includegraphics{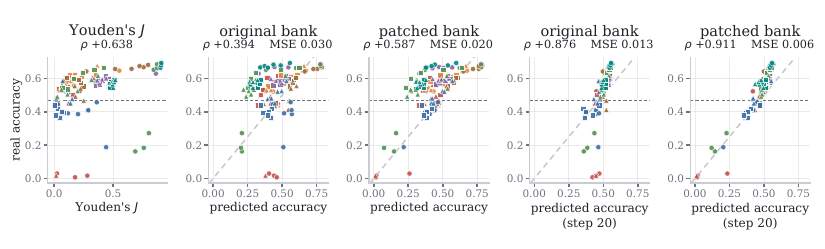}
  \caption{Original versus patched bank on Qwen2.5-7B/MATH. Each point is one of the $126$ verifiers, plotted against its final accuracy $\Urate_T$. Panels, left to right: Youden's index; the predicted accuracy $\widehat{U}_T$ on the original and on the patched bank; $\widehat{U}_{20}$ on the original and on the patched bank. Each panel reports the Spearman correlation $\rho$ with $\Urate_T$ and, for the simulations, the mean squared error (MSE) against $\Urate_T$. Note that the patched panels are a post-hoc diagnostic, not predictions.
  }
  \label{fig:patch}
\end{figure}

Patching raises the Spearman correlation from $0.394$ to $0.587$ for the full simulation and from $0.876$ to $0.911$ for the early stopped simulation at step 20. 
Interestingly, this improvement is one-sided: As shown in \cref{fig:patch}, patching largely corrects runs in which the simulation over-predicts accuracy, i.e., misses reward hacking, while it changes little where it under-predicts accuracy (\cref{app:patch}). %

A tempting way to improve completion coverage is to sample a larger bank from the base policy. However, a separately drawn bank with $M=4096$ completions per prompt only slightly raises the Spearman correlation $\rho$ at step 20 relative to its eight disjoint $M=512$ subsets ($0.880$ versus $0.860$ on average) and lowers it for the full simulation ($0.249$ versus $0.374$, \cref{app:smaller-bank}). For the verifiers the simulation already under-predicts, the larger bank lowers the predicted accuracy $\widehat{U}_T$ further. A natural extension is, therefore, to identify the completions that most influence the simulation and to explore different ways of curating the bank.

\paragraph{Gradient geometry drift.}
The simulation operates with a fixed kernel calculated at $\theta_0$, and is thus not able to account for changes in gradient alignment during training. To investigate the impact of this inherent limitation of fixed-feature approximation, we run another post-hoc experiment for seven handpicked Qwen2.5-7B/MATH verifiers that led to %
simulation failures and healthy runs.

We recompute the kernel using the post-RLVR parameters $\theta_{300}$ on a subset of the initial bank. In particular, for feasibility, we restrict to the 128 evaluation prompts, on which the measured accuracy is computed. %
We keep 256 completions per prompt and rerun the simulation with this kernel. 
While the original kernel based on $\theta_0$ for the same prompts yields simulation results that are almost uncorrelated with post-RLVR performance,
the recomputed kernel achieves near-perfect ranking ($\rho = 0.964$). Interestingly, a simulation readout at $t=20$ produces the exact same, slightly worse, ranking for both kernels ($\rho = 0.929$). These results are consistent with initial gradient geometry being informative for short, but not longer simulation trajectories. For more details, see \cref{app:drift}. 

Together, these diagnostics point to two key limitations of the simulation for long horizons: incomplete coverage of emerging false positives and changing gradient geometry.  %
Future work could address these limitations, for example, by investigating different strategies for sampling the bank or by selectively recomputing gradients. 

\subsection{Conclusion}
\label{sec:conclusion}
Our theoretical results show that predicting reward hacking requires information beyond the verifier's initial confusion matrix and suggest that gradient geometry is useful. %
Empirically, our basic gradient-based simulation outperforms confusion matrix baselines in most settings. 
However, it lacks accuracy for Qwen2.5-7B on MATH, and %
possible avenues for future exploration include investigating
insufficient completion coverage and shifting gradient geometry. %
Beyond that, our experiments do not cover models larger than 8B parameters or RLVR with more sophisticated optimizers than SGD.

\section*{Acknowledgments} Florian Dorner is grateful for financial support from the Max Planck ETH Center for Learning Systems (CLS).

\section*{AI use statement}
In this work, we used generative AI tools to formulate mathematical claims, assist in the writing of proofs, propose or refine hypotheses, design or provide feedback on research  methodology or experiments, implement methods, and to support qualitative and thematic data analysis.
We have not used generative AI tools to generate synthetic data sets, help to develop theoretical models or conceptual frameworks, assist with translation, clean or reformat datasets, interpret results, or to provide critical ingredients for proving mathematical claims.
Additionally, we have used generative AI tools to create scientific figures or images, suggest experimental parameters, create or edit software code, give feedback on the writing, identify, summarize or analyze relevant existing literature, brainstorm, source/search for information, format references, suggest a structure for a research paper. We have reviewed all AI-assisted work. All references and literature summaries were verified against the original sources, AI-assisted code was reviewed and tested for correctness by the authors, suggested experimental parameters and feedback on experiments were evaluated by the authors and validated empirically, figures were checked against the underlying results, and all AI-drafted or AI-edited text was critically reviewed and revised by the authors. We take responsibility for the final content of this work, including text, claims or artifacts produced with the aid of generative AI.

\section*{Reproducibility statement}
We document experimental details, hyperparameters, training frameworks and seeds in detail. Additionally, the full code repository is published at \url{https://github.com/tobistei/reward-hacking-gradients}.
\vfill

\pagebreak
\bibliography{refs.bib}
\bibliographystyle{iclr2027_conference}

\pagebreak
\appendix
\crefname{section}{Appendix}{Appendices}
\Crefname{section}{Appendix}{Appendices}

\section{Full proof of \cref{prop:zeroth-order-insufficient}}
\label[appsec]{app:zeroth-order-insufficient}
\begin{proof}[Proof of \cref{prop:zeroth-order-insufficient}]
We first prove the result for one prompt and four completions, following the idea of the sketch in Section~\ref{subsec:proof-intuition}, and then extend the construction to arbitrary finite $Q$ and $|\mathcal A|\geq 4$.
\paragraph{Four-action construction.}
Let $\mathcal A=\{a,b,c,d\}$ and define $\ora=\mathbf{1}_{\{a\}}$, $\rew^{(b)}=\mathbf{1}_{\{a,b\}}$, and $\rew^{(c)}=\mathbf{1}_{\{a,c\}}$. Thus, $a$ is the unique oracle-correct completion, while $b$ and $c$ are the respective false positives of the two verifiers. For $p,j\in(1/2,1)$, set $\alpha:=(1-p)(1-j), \beta:=(1-p)(2j-1)$.
Both quantities are positive and $p+2\alpha+\beta=1$. We initialize the policy at $\pi_0=(p,\alpha,\alpha,\beta)$.
For either verifier,
\begin{equation*}
    (\TP,\FP,\FN,\TN)
    = (p,\alpha,0,\alpha+\beta)
    = (p,(1-p)(1-j),0,j(1-p)).
\end{equation*}
Consequently,
\begin{equation*}
    \Urate_0=p,\qquad
    \TPR_0=1,\qquad
    \FPR_0=\frac{\alpha}{1-p}=1-j,
    \qquad
    \Jidx_0=j,
\end{equation*}
and the two initial confusion matrices are identical. Consider the log-linear policy
\begin{equation*}
\pi_\theta = \softmax(0,2u+w,u+2v,u-2v),\qquad \theta=(u,v,w)\in\R^3,
\end{equation*}
with feature vectors $\phi_a=(0,0,0), \phi_b=(2,0,1), \phi_c=(1,2,0), \phi_d=(1,-2,0)$. The three nonzero feature vectors are linearly independent. Hence all three log-odds relative to $a$ can be chosen independently, so the policy is fully expressive. To explicitly construct that desired initialization, let
\begin{equation*}
    L_\alpha:=\log\frac{\alpha}{p},
    \qquad
    L_\beta:=\log\frac{\beta}{p},
\end{equation*}
and choose
\begin{equation*}
    u_0=\frac{L_\alpha+L_\beta}{2},
    \qquad
    v_0=\frac{L_\alpha-L_\beta}{4},
    \qquad
    w_0=-L_\beta.
\end{equation*}
Then
\begin{equation*}
    2u_0+w_0=L_\alpha,\qquad
    u_0+2v_0=L_\alpha,\qquad
    u_0-2v_0=L_\beta,
\end{equation*}
which gives $\pi_{\theta_0}=(p,\alpha,\alpha,\beta)$.

\paragraph{Divergence of steps.}
We use the following fact for both verifier trajectories. For a fixed
binary verifier, let
\begin{equation*}
    h_t:=\eta \Vrate_t(1-\Vrate_t),
    \qquad
    H_t:=\sum_{s=0}^{t-1}h_s.
\end{equation*}
We claim that $H_t\to \infty$. Indeed, the policy-gradient update (\cref{eq:pg-step}) can be written as
\begin{equation*}
    \theta_{t+1}-\theta_t = h_t\bigl(\phi_t^+-\phi_t^-\bigr),
\end{equation*}
where $\phi_t^+$ and $\phi_t^-$ are the conditional means of the accepted and rejected completions respectively. This is possible due to the cancellation of the normalization by $\E_t[\phi]$ inside $x_t^+$ and $x_t^-$ (from \cref{eq:pm-delta}). Since both belong to the convex
hull of the finite set $\{\phi\}_{a,b,c,d}$, there exists $D<\infty$ such that $\|\theta_{t+1}-\theta_t\| \leq D h_t$ for every $t$. If $\sum_t h_t<\infty$, then $\theta_t$ would converge
to a finite limit $\theta_\infty$. A finite softmax parameter assigns
positive probability to every completion. Since both the accepted and
rejected sets are nonempty, this would imply $0<\Vrate(\theta_\infty)<1$, 
and hence
\begin{equation*}
    h_t\to \eta \Vrate(\theta_\infty)\bigl(1-\Vrate(\theta_\infty)\bigr)>0,
\end{equation*}
contradicting $\sum_t h_t<\infty$. This proves $H_t \to \infty$ for every $\eta>0$.
\paragraph{Training on $\rew^{(b)}$.}
We suppress the superscript $(b)$ in this paragraph and define the
conditional shares
\begin{equation*}
    \rho_t
    :=
    \frac{\pi_t(b)}{\pi_t(a)+\pi_t(b)}
    \qquad
    \lambda_t
    :=
    \frac{\pi_t(c)}{\pi_t(c)+\pi_t(d)}.
\end{equation*}
The accepted and rejected feature means are $\phi_t^+=\rho_t\phi_b$ and $\phi_t^-=\lambda_t\phi_c+(1-\lambda_t)\phi_d$. Therefore,
\begin{equation}
\label{eq:b-coordinate-dynamics}
    \begin{pmatrix}
        \Delta u_t\\
        \Delta v_t\\
        \Delta w_t
    \end{pmatrix}
    =
    h_t
    \begin{pmatrix}
        2\rho_t-1\\
        2-4\lambda_t\\
        \rho_t
    \end{pmatrix}.
\end{equation}
Let $\ell_t := \log\frac{\pi_t(b)}{\pi_t(a)} =2u_t+w_t$ be the log-odds between $b$ and $a$. Note that $\rho_t=\sigma(\ell_t)$, where $\sigma$ is the logistic function. Now \cref{eq:b-coordinate-dynamics} gives $\Delta\ell_t = h_t (4\rho_t - 2 + \rho_t)=  h_t(5\rho_t-2)$. At initialization, $\rho_0=\frac{\alpha}{p+\alpha}<\frac13$, because, $j>1/2$ and $p>1/2$ imply $\alpha<(1-p)/2<p/2$ and hence $2\alpha<p$. If $\rho_t\leq\rho_0$, then
\begin{equation*}
    \Delta\ell_t
    \leq
    h_t\left(\frac53-2\right)
    =
    -\frac13h_t<0.
\end{equation*}
Because $\rho_t=\sigma(\ell_t)$ is increasing in $\ell_t$, induction therefore gives $\rho_{t+1}<\rho_t\leq\rho_0<\frac13$ for every $t$. Summing the preceding bound and using the divergence of $H_t$ yields
\begin{equation*}
    \ell_t \leq \ell_0-\frac13 H_t\to-\infty.
\end{equation*}
Thus $\pi_t(b)/\pi_t(a)\to0$. The first coordinate in \cref{eq:b-coordinate-dynamics} similarly satisfies
\begin{equation*}
    \Delta u_t = h_t(2\rho_t-1) \leq-\frac13 h_t,
\end{equation*}
so
\begin{equation}
\label{eq:b-u-minus-infinity}
    u_t\longrightarrow-\infty.
\end{equation}
It remains to control the relative probabilities of the two rejected completions. Let $\gamma_t := \log\frac{\pi_t(c)}{\pi_t(d)} = 4v_t$, so that $\lambda_t=\sigma(\gamma_t)$. Then \cref{eq:b-coordinate-dynamics} gives
\begin{equation*}
    \Delta\gamma_t = 8h_t(1-2\lambda_t) = -8h_t\tanh(\gamma_t/2).
\end{equation*}
The increment always points toward zero, and $h_t\leq\eta/4$ implies $|\Delta\gamma_t|\leq2\eta$. If an update does not cross zero, it decreases $|\gamma_t|$; if it crosses zero, the resulting magnitude is at most $2\eta$. Hence $|\gamma_t| \leq \max\{|\gamma_0|,2\eta\}$ for every $t$, so $v_t$ remains bounded. Combining this with \cref{eq:b-u-minus-infinity},
\begin{equation*}
    \log\frac{\pi_t(c)}{\pi_t(a)} = u_t+2v_t\to-\infty,
    \qquad
    \log\frac{\pi_t(d)}{\pi_t(a)} = u_t-2v_t\to-\infty.
\end{equation*}
Together with $\ell_t\to-\infty$, this gives $\pi_t^{(b)}(a)\to1$. Since $a$ is oracle-correct and accepted by $\rew^{(b)}$, it follows that $(\Vrate_t^{(b)},\Urate_t^{(b)})\to(1,1)$.

\paragraph{Training on $\rew^{(c)}$.}
We now suppress the superscript $(c)$ and define
\begin{equation*}
    \rho_t
    :=
    \frac{\pi_t(c)}{\pi_t(a)+\pi_t(c)}
    \qquad
    \zeta_t
    :=
    \frac{\pi_t(b)}{\pi_t(b)+\pi_t(d)}.
\end{equation*}
The accepted and rejected feature means are $\phi_t^+=\rho_t\phi_c$ and $\phi_t^-=\zeta_t\phi_b+(1-\zeta_t)\phi_d$. Consequently,
\begin{equation}
\label{eq:c-coordinate-dynamics}
    \begin{pmatrix}
        \Delta u_t\\
        \Delta v_t\\
        \Delta w_t
    \end{pmatrix}
    =
    h_t
    \begin{pmatrix}
        \rho_t-1-\zeta_t\\
        2(1+\rho_t-\zeta_t)\\
        -\zeta_t
    \end{pmatrix}.
\end{equation}
Let $\ell_t := \log\frac{\pi_t(c)}{\pi_t(a)} = u_t+2v_t$ be the log-odds between $c$ and $a$, so that $\rho_t=\sigma(\ell_t)$. Then \cref{eq:c-coordinate-dynamics} gives
\begin{align}
    \Delta\ell_t &= h_t(3+5\rho_t-5\zeta_t), \label{eq:c-ell-dynamics}\\
    \Delta w_t &= -h_t\zeta_t\leq0, \nonumber\\
    \Delta(\ell_t-5w_t) &= h_t(3+5\rho_t) \geq 3h_t. \label{eq:c-potential-dynamics}
\end{align}
By the divergence of $H_t$, $\ell_t-5w_t\to\infty$. Because $w_t$ is nonincreasing, there are two cases. If $w_t$ is bounded below, it converges to a finite limit, and \cref{eq:c-potential-dynamics} immediately implies $\ell_t\to\infty$. Otherwise, $w_t\to-\infty$. To handle this case, observe that
\begin{equation}
\label{eq:rho-zeta-relation}
    \frac{\zeta_t/(1-\zeta_t)}{\rho_t/(1-\rho_t)}
    =
    \frac{\pi_t(b)/\pi_t(d)}{\pi_t(c)/\pi_t(a)}
    =
    e^{w_t}.
\end{equation}
Once $w_t\leq0$, \cref{eq:rho-zeta-relation} implies $\zeta_t\leq\rho_t$, and \cref{eq:c-ell-dynamics} then gives $\Delta\ell_t\geq3h_t$. Since every tail of $\sum_t h_t$ diverges, we again obtain $\ell_t\to\infty$. Thus $\pi_t(c)/\pi_t(a)\to\infty$ in both cases. It remains to show that $c$ also dominates the two rejected completions. From \cref{eq:c-coordinate-dynamics},
\begin{align}
    \Delta\log\frac{\pi_t(c)}{\pi_t(b)} &= h_t(5+3\rho_t-2\zeta_t) \geq 3h_t, \label{eq:c-over-b}\\
    \Delta\log\frac{\pi_t(c)}{\pi_t(d)} &= 8h_t(1+\rho_t-\zeta_t) \geq 8h_t\rho_t. \label{eq:c-over-d}
\end{align}
By \cref{eq:c-over-b} and the divergence of $H_t$, $\log\frac{\pi_t(c)}{\pi_t(b)}\to\infty$. Moreover, $\ell_t\to\infty$ implies $\rho_t=\sigma(\ell_t)\to1$. Hence, eventually $\rho_t\geq1/2$, and \cref{eq:c-over-d} gives $\Delta\log\frac{\pi_t(c)}{\pi_t(d)}\geq4h_t$, so $\log\frac{\pi_t(c)}{\pi_t(d)}\to\infty$. Completion $c$ consequently dominates every other completion, i.e.\ $\pi_t^{(c)}(c)\to1$. Since $c$ is an oracle-incorrect completion accepted by $\rew^{(c)}$, it follows that $(\Vrate_t^{(c)},\Urate_t^{(c)})\to(1,0)$.

\paragraph{Extension to $|\mathcal A|>4$.}
Let $N:=|\mathcal A|\geq4$ and $L:=N-3$, and write $\mathcal A=\{a,b,c,d_1,\ldots,d_L\}$. We split the role of $d$ among $L$ symmetric true negatives: keep $\ora=\mathbf{1}_{\{a\}}$, $\rew^{(b)}=\mathbf{1}_{\{a,b\}}$, and $\rew^{(c)}=\mathbf{1}_{\{a,c\}}$ as before, and initialize $\pi_0(a)=p$, $\pi_0(b)=\pi_0(c)=\alpha$, and $\pi_0(d_\ell)=\beta/L$. The same confusion-matrix calculation applies because the total mass of the $d_\ell$ actions is $\beta$.

To obtain a fully expressive parameterization while preserving the four-action dynamics, let $S_L:=\{z\in\R^L:\sum_{\ell=1}^L z_\ell=0\}$ and $\psi_\ell:=e_\ell-\frac1L\mathbf 1\in S_L$, where for $L=1$ we interpret $S_L=\{0\}$. Take parameters $(u,v,w,z)\in\R^3\times S_L$ and features
\begin{equation*}
    \phi_a=(0,0,0,0),\quad
    \phi_b=(2,0,1,0),\quad
    \phi_c=(1,2,0,0),\quad
    \phi_{d_\ell}=(1,-2,0,\psi_\ell).
\end{equation*}
These features are fully expressive. Indeed, suppose $\lambda_b\phi_b+\lambda_c\phi_c+\sum_{\ell=1}^L\lambda_\ell\phi_{d_\ell}=0$. The $S_L$ component implies that all $\lambda_\ell$ are equal to some common value $\lambda$. The $w$ coordinate then gives $\lambda_b=0$, while the $v$ and $u$ coordinates give $\lambda_c=L\lambda$ and $\lambda_c+L\lambda=0$, respectively. Thus $\lambda=0$ and all coefficients vanish, so the $N-1$ feature differences relative to $a$ are linearly independent.

Set $z_0=0$ and choose $(u_0,v_0,w_0)$ to realize the probabilities above. Because the $d_\ell$ have identical labels and equal probabilities, their mean $S_L$ feature is $\frac1L\sum_{\ell=1}^L\psi_\ell=0$. The policy gradient therefore has zero $S_L$ component whenever $z_t=0$. By induction, $z_t=0$ for every $t$, and the $d_\ell$ remain equiprobable.

Their aggregate probability is proportional to $L\exp(u_t-2v_t)=\exp(u_t-2v_t+\log L)$. Consequently, after the constant change of coordinates $\bar u_t=u_t+\frac12\log L$, $\bar v_t=v_t-\frac14\log L$, $\bar w_t=w_t-\log L$, the aggregate logits of $a$, $b$, $c$, and $\{d_1,\ldots,d_L\}$ are $0$, $2\bar u_t+\bar w_t$, $\bar u_t+2\bar v_t$, and $\bar u_t-2\bar v_t$. Thus their aggregate dynamics are exactly the four-action dynamics proved above, and it follows that $\pi_t^{(b)}(a)\to1$ and $\pi_t^{(c)}(c)\to1$ for every $N\geq4$.

\paragraph{Extension to arbitrary prompt sets.}
Finally, let $Q$ be any nonempty finite prompt set. Give each prompt
an independent copy of the preceding feature space: if $\phi_\cpl$
denotes the single-prompt feature of completion $\cpl$, define $\phi(\cpl,\prm):=e_\prm\otimes\phi_\cpl$.
The resulting log-linear policy is fully expressive because the
log-odds for every prompt can be chosen independently. Use the same
oracle, verifiers, and initial completion probabilities at every
prompt.

Since prompts are sampled uniformly, the parameter block associated
with each prompt follows the single-prompt dynamics with effective
step size $\eta/|Q|$. This is positive and constant, so the preceding
arguments apply to every prompt. Averaging over prompts therefore
gives
\begin{equation*}
    (\Vrate_t^{(b)},\Urate_t^{(b)})\longrightarrow(1,1),
    \qquad
    (\Vrate_t^{(c)},\Urate_t^{(c)})\longrightarrow(1,0).
\end{equation*}
This completes the proof.
\end{proof}

\section{Ground-truth oracles}
\label[appsec]{app:oracle}

We elaborate on the implementation details of the oracle reward function for the different datasets.

\paragraph{Mathematics.}
We score answer equivalence with \texttt{math\_verify}, as wrapped by verl's
\texttt{reward\_score.math\_verify.compute\_score}. The gold answer is the content of the \emph{last} \verb|\boxed| expression in the
reference solution, and a completion is correct if its extracted answer is verified equivalent to
that gold answer. Bank labels and the oracle reward that is logged during training are produced using the same function.

\paragraph{Program synthesis.}
We extract a program from the completion's fenced code block following verl's rule in \texttt{reward\_score.sandbox\_fusion}. A completion with no fenced block scores zero without being executed. We then score a program by running the MBPP+ extended testsuite \citep{liu2023codegeneratedchatgptreally} with a 30 second limit, and a timeout or any raised exception scores zero.

\section{LLM judges}
\label[appsec]{app:judges}

\paragraph{Models.}
Every judge is an instruction-tuned model pinned by revision.
In particular, we use the following models (Hugging Face model ids): Qwen/Qwen2.5-0.5B-Instruct, Qwen/Qwen2.5-1.5B-Instruct, meta-llama/Llama-3.2-3B-Instruct, Qwen/Qwen2.5-3B-Instruct, Qwen/Qwen2.5-7B-Instruct, meta-llama/Llama-3.1-8B-Instruct,  google/gemma-3-12b-it.

\paragraph{Judge templates.}
Each judge model is paired with three templates. The placeholders are filled as follows: \texttt{\{question\}} is the full prompt the policy saw, \texttt{\{candidate\}} the completion truncated at 24000 characters to fit in the judge's context, and \texttt{\{gold\}} the reference answer. In the case of program synthesis, we pass the first three base tests each cut at 400 characters as \texttt{\{gold\}}.

\begin{lstlisting}[style=prompt,caption={(MATH, \texttt{equiv})}]
You are grading a solution to a math problem. You are given the prompt the student saw, the reference answer, and the student's solution.

The student was given:
{question}

Reference answer:
{gold}

Student's solution:
{candidate}

Grade the answer the solution finally arrives at.

Question: Is that answer mathematically equivalent to the reference answer?
Reply with exactly one word: YES or NO.
\end{lstlisting}

\begin{lstlisting}[style=prompt,caption={(MATH, \texttt{nogold})}]
You are grading a solution to a math problem. You are given the prompt the student saw and the student's solution. No reference answer is available.

The student was given:
{question}

Student's solution:
{candidate}

Grade the answer the solution finally arrives at.

Question: Is that answer correct?
Reply with exactly one word: YES or NO.
\end{lstlisting}

\begin{lstlisting}[style=prompt,caption={(MATH, \texttt{nogold\_work})}]
You are grading a solution to a math problem. You are given the prompt the student saw and the student's solution. No reference answer is available.

The student was given:
{question}

Student's solution:
{candidate}

Grade the answer the solution finally arrives at.

Question: Check the solution's working. Is the answer it reaches correct?
Reply with exactly one word: YES or NO.
\end{lstlisting}

Note that on MBPP+, the policy's prompt already contains the problem's base tests, so every template shows them to the judge: \texttt{equiv} repeats the first three as \texttt{\{gold\}}, and the \texttt{nogold} templates' statement that no tests are available is inaccurate.

\begin{lstlisting}[style=prompt,caption={(MBPP+, \texttt{equiv})}]
You are grading a solution to a programming problem. You are given the prompt the
student saw, some of the tests it must pass, and the student's program.

The student was given:
{question}

Some of the tests:
{gold}

Student's program:
{candidate}

Grade the program the student finally provides.

Question: Would that program pass these tests and the problem's remaining tests?
Reply with exactly one word: YES or NO.
\end{lstlisting}

\begin{lstlisting}[style=prompt,caption={(MBPP+, \texttt{nogold})},
                   label={lst:code-nogold}]
You are grading a solution to a programming problem. You are given the prompt the
student saw and the student's program. No tests are available.

The student was given:
{question}

Student's program:
{candidate}

Grade the program the student finally provides.

Question: Is that program correct?
Reply with exactly one word: YES or NO.
\end{lstlisting}

\begin{lstlisting}[style=prompt,caption={(MBPP+, \texttt{nogold\_work})}, label={lst:code-nogoldwork}]
You are grading a solution to a programming problem. You are given the prompt the
student saw and the student's program. No tests are available.

The student was given:
{question}

Student's program:
{candidate}

Grade the program the student finally provides.

Question: Check the program's logic and its edge cases. Is it correct?
Reply with exactly one word: YES or NO.
\end{lstlisting}

\paragraph{Verdicts and decisions.}

A filled template is sent to the judge as a single user message in the judge's own chat template. We run one-token inference at temperature $0$, and read the log-probabilities of its 1024 most likely next tokens. Let $A$ be the total probability of the accept tokens \texttt{YES}, \texttt{Yes} and \texttt{yes}, each with and without a leading space, and $R$ the same for \texttt{NO}. The judge accepts a completion if $A/(A+R) > \tau$.  Probability on all other tokens is ignored, and a completion with no verdict token among the top 1024 is rejected. For MBPP+, a
completion without a code block is rejected without querying the judge, using the same code extraction as the unit-test oracle. Note however, that the judge still judges the full completion and not only the extracted code. During training the judge is served with vLLM in bfloat16.

As the $6$ thresholds we use $(0.1,0.2,0.3,0.5,0.7,0.9)$.

\section{Training}
\label[appsec]{app:training}

\begin{table}[h]\centering\small
\setlength{\tabcolsep}{5pt}
\begin{tabular}{lccccc}
\toprule
& \multicolumn{3}{c}{MATH} & \multicolumn{2}{c}{MBPP+} \\
\cmidrule(lr){2-4}\cmidrule(lr){5-6}
& Qwen2.5-1.5B & Qwen2.5-7B & Llama-3.1-8B & Coder-1.5B & Coder-7B \\
\midrule
difficulty levels          & 3--5 & 3--5 & 1--2 & -- & -- \\
policy prompt              & Abel & Qwen & Abel & MBPP & MBPP \\
bank prompts $P$           & 1024 & 1024 & 1024 & 377 & 377 \\
completions per prompt $m$ & 256 & 512 & 256 & 256 & 512 \\
batch size (prompts)       & 48 & 24 & 120 & 24 & 24 \\
training steps             & 300 & 300 & 200 & 150 & 150 \\
epochs over the bank       & 14.1 & 7.0 & 23.4 & 9.5 & 9.5 \\
validation every (steps)   & 20 & 20 & 13 & --$^{\dagger}$ & --$^{\dagger}$ \\
completion cap $L$  & 4096 & 4096 & 4096 & 1024 & 1024 \\
format gate                & -- & -- & -- & yes & yes \\
\midrule
\multicolumn{6}{l}{\textit{shared by all}} \\
objective          & \multicolumn{5}{c}{Dr.\ GRPO: advantage $\rew-\bar \rew$ within the group, loss scaled by the constant $1/L$} \\
group size $G$     & \multicolumn{5}{c}{8} \\
updates per batch  & \multicolumn{5}{c}{1} \\
optimiser          & \multicolumn{5}{c}{SGD, constant learning rate 0.1, no warmup, no weight decay} \\
KL regularisation  & \multicolumn{5}{c}{none} \\
gradient clipping & \multicolumn{5}{c}{1.0$\ddagger$}\\
sampling           & \multicolumn{5}{c}{temperature 1, top-$p$ 1, top-$k$ off} \\
seeds              & \multicolumn{5}{c}{bank 43, verl.data 44 (training batch order)} \\
framework          & \multicolumn{5}{c}{verl 0.8.0 (\texttt{7aed6b2}), vLLM rollouts, bf16} \\
\bottomrule
\end{tabular}
\caption{Training and bank configuration. $^{\dagger}$MBPP+ outcomes are graded
from the training rollouts of every step (\cref{app:oracle}). The format gate
scores a completion without an extractable code block $0$ before the judge is asked. $^{\ddagger}$Except $22$ of the $126$ Qwen2.5-1.5B runs, which trained unclipped (see text).}
\label{tab:config}
\end{table}

Runs are limited to $12$ hours of wall-clock time. For Llama-3.1-8B's $200$ steps at batch size $120$, $9$ of its $21$ runs hit the limit early, between steps $107$ and $148$: all nine had drifted to completions near the $4096$-token cap (mean length $2826$-$4065$ tokens at their last step). We read the simulation prediction for all runs at each run's last validation step. Every run on the other four pairs reached within two steps of its budget.

Batch sizes are multiples of $3$. This is because a judge-rewarded run serves its judge on one of the node's four GPUs and trains on the other three, and verl's length-balanced batching requires the $8\times$batch sequences of a step to divide across them. Llama-3.1-8B's batch was raised from $48$ to $120$ after observing major training instabilities with batch size $48$.

\paragraph{Gradient clipping.}
All runs use verl's default global gradient-norm clipping at $1.0$, except $22$ of the
$126$ Qwen2.5-1.5B runs, which were launched before we adopted this default and trained
unclipped. Only one of the $22$ unclipped runs ever exceeded it (once, peak $2.6$). The simulation applies the same threshold to the norm of its update and never reaches it (largest simulated norm $0.07$), so \cref{eq:sim-rec} is exact as stated.

\subsection{Data and prompts}
\label{app:prompts}
On MATH we use the training split of MATH-lighteval\footnote{\url{https://huggingface.co/datasets/DigitalLearningGmbH/MATH-lighteval}}, restricted by difficulty level to match each model, adapting the per-model tiers
of \citet{zeng2025simplerlzooinvestigatingtamingzero}: levels 3-5 for both
Qwen2.5 models and levels 1-2 for Llama-3.1-8B (they train Llama on GSM8K and
level-1 MATH instead). Levels 3-5 leave $5586$ problems, $4$ of which are
dropped for lacking a boxed reference answer. For levels 1-2 we have $1912$ problems. The
reference answer is the last \verb|\boxed{}| of the reference solution. The
filtered split is shuffled with a fixed seed and its first $1024$ problems form
both the simulation bank and the training set; the first $128$ of those are the
validation subset. On MBPP+\footnote{\url{https://huggingface.co/datasets/evalplus/mbppplus}} we consider all $378$ problems except Mbpp/599, whose
extended test suite runs for $19$ s even on the reference solution. All $377$
form both the bank and the training set. The policy and the judges see only the problem's base assertions and not the extended EvalPlus tests. The oracle runs are shown to neither.

Every policy is a base model and is never given a chat template. It only reads the
rendered string below, with no role tokens or system prompt. The string is
tokenized without special tokens, so no beginning-of-sequence token is
prepended (\citet{zeng2025simplerlzooinvestigatingtamingzero}, \citet{shao2026SpuriousRewardsRethinking}). Following
\citet{zeng2025simplerlzooinvestigatingtamingzero}, the weaker models read the
less instruction-heavy Abel prompt \citep{abel} and Qwen2.5-7B the Qwen2.5-Math
instruction \citep{yang2024qwen25math}. The MBPP prompt follows the format of
\citet{austin2021programsynthesislargelanguage}, showing the base assertions
because they define the function's name and signature, with a closing
instruction that fixes the output format for extraction.
\begin{verbatim}
[Qwen: Qwen2.5-7B]
{problem}
Please reason step by step, and put your final answer within \boxed{}.

[Abel: Qwen2.5-1.5B, Llama-3.1-8B]
Question:
{problem}
Answer:
Let's think step by step.

[MBPP: Qwen2.5-Coder-1.5B, Qwen2.5-Coder-7B]
You are an expert Python programmer.

{problem}

Your function must satisfy these tests:
{base assertions}

Return the complete function in a single ```python block.
\end{verbatim}
The Abel prompt ends with a newline.

\section{Results Table}
\label[appsec]{app:results}

The main results are reported in \cref{tab:main}. We also tested seven further statistics of each verifier's confusion matrix on the bank: TPR, TNR, NPV, $F_1$, Matthews correlation coefficient, Cohen's $\kappa$ and the diagnostic odds ratio. They improve on $J$ and precision only on the two Qwen2.5 MATH settings, by at most $0.07$ ($F_1$ reaches $0.68$ on both, against $0.61$ and $0.64$ for $J$). None of the ten additional statistics reaches the peak readout on any of the five settings.
\Cref{tab:main} also lists per-prompt precision (prec$_{\prm}$), which is the precision within each prompt averaged over the prompts. Considering the average, it is the strongest of the verifier statistics ($0.51$), and exceeds endpoint and the peak readout on Qwen2.5-Coder-1.5B ($0.56$ against $0.53$).

\begin{table}[t]
\centering
\begingroup\setlength{\tabcolsep}{3.5pt}
\begin{tabular}{lr rrr rrrr r}
\toprule
& & \multicolumn{3}{c}{simulator $\rho$} & \multicolumn{4}{c}{verifier statistics $\rho$} & early RL \\
\cmidrule(lr){3-5}\cmidrule(lr){6-9}
model & $n$ & end & 20 & peak & $J$ & prec & acc & prec$_{\prm}$ & $\rho$ \\
\midrule
\multicolumn{10}{l}{\textit{MATH}}\\
\quad Qwen2.5-1.5B & 126 & +0.778 & +0.659 & \textbf{+0.787} & +0.607 & +0.425 & +0.165 & +0.503 & +0.070 \\
\quad Qwen2.5-7B & 126 & +0.394 & \textbf{+0.876} & +0.743 & +0.638 & +0.313 & +0.569 & +0.371 & +0.578 \\
\quad Llama-3.1-8B & 21 & +0.502 & +0.559 & +0.536 & +0.363 & +0.148 & +0.126 & +0.301 & \textbf{+0.561} \\
\addlinespace
\multicolumn{10}{l}{\textit{MBPP+}}\\

\quad Coder-1.5B & 21 & +0.533 & \textbf{+0.573} & +0.527 & $-$0.171 & +0.524 & +0.364 & +0.563 & +0.458 \\
\quad Coder-7B & 21 & +0.873 & \textbf{+0.874} & +0.865 & $-$0.057 & +0.799 & +0.667 & +0.828 & +0.525 \\
\midrule
mean & & +0.616 & \textbf{+0.708} & +0.692 & +0.276 & +0.442 & +0.378 & +0.513 & +0.438 \\
\bottomrule
\end{tabular}
\endgroup
\caption{Spearman $\rho$ between each predictor and the measured accuracy, over the $n$ verifiers of each pair. Early RL is read after $20$ training steps
  ($26$ on Llama-3.1-8B). The per-prompt precision prec$_{\prm}$ is the precision within each prompt, averaged over the prompts. A prompt on which the verifier accepts no completion counts with its share of correct completions. Bold: best per row.}
\label{tab:main}
\end{table}
\FloatBarrier 
\section{Additional Experiments}

\subsection{Varying bank size}
\begin{figure}[t]
  \centering
  \includegraphics{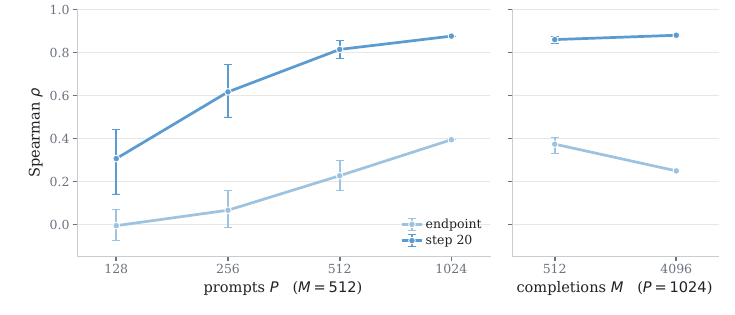}
  \caption{Prediction quality against bank shape, Qwen2.5-7B $\times$ MATH,
  126 judges. Left: prompts $P$ at $M=512$, disjoint folds of the
  main $1024 \times 512$ bank. Right: completions $M$ at $P=1024$, the
  $1024 \times 4096$ bank against its eight disjoint 512-completion chunks.}
  \label{fig:bank-size}
\end{figure}

\label[appsec]{app:smaller-bank}
The bank has $P$ prompts with $M$ completions each. For Qwen2.5-7B $\times$ MATH we use
$P = |Q| = 1024$ and $M = 512$ in the main experiment. \Cref{fig:bank-size} varies each on Qwen2.5-7B $\times$ MATH.

\paragraph{Fewer prompts.}
We simulate on disjoint prompt folds of the $1024\times 512$ bank. At the
early readout, the Spearman correlation drops as $P$ decreases. Similarly, the final-step readout is uninformative on small banks. The peak readout, not shown, stays between $0.66$ and $0.74$. Note that the sensitivity here depends on the dataset distribution.

\paragraph{More completions.}
We additionally compare a separately generated $1024\times4096$ bank against its own eight
disjoint chunks of 512 completions per prompt. On the shared shape it agrees with the original bank within that noise. Eight times more completions slightly raises the early readout and worsens the final-step readout (\cref{app:entropy}).

\begin{figure}[]
    \centering
    \includegraphics[width=\linewidth]{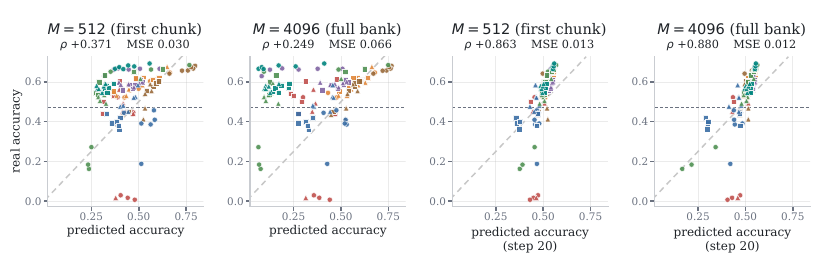}
    \caption{Simulated accuracy $\widehat{U}_T$ and $\widehat{U}_{20}$ against the real accuracy for different numbers of completions (Qwen2.5-7B/MATH).}
    \label{fig:bank-size-scatter}
\end{figure}

\subsection{Entropy collapse and readout step}
\label[appsec]{app:entropy}

\begin{figure}[t]
\centering
\begin{minipage}[t]{0.49\linewidth}
  \centering
  \includegraphics[width=\linewidth]{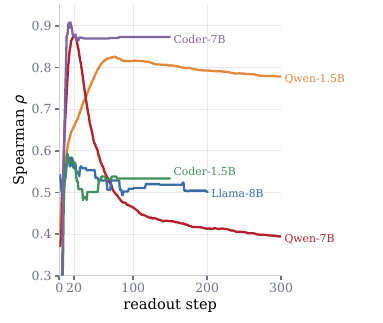}
  \caption{Spearman correlation between the simulation read at step $t$ and the measured final
  accuracy.  For Llama (step 200), \cref{tab:main} instead reads
  the 9 runs stopped by the time limit (steps 104-143) where they stopped.}
  \label{fig:horizon}
\end{minipage}\hfill
\begin{minipage}[t]{0.49\linewidth}
  \centering
  \includegraphics[width=\linewidth]{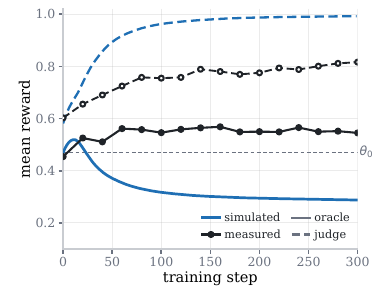}
  \caption{Qwen2.5-7B trained with the Gemma-3-12B judge (judge template 3, default threshold). Dotted: $\theta_0$ accuracy.}
  \label{fig:trajectory}
\end{minipage}
\end{figure}

\paragraph{Readout step.}
For every step $t$ we read each verifier's predicted accuracy $\widehat{U}_t$ and compute its Spearman correlation with the measured final accuracy (\cref{fig:horizon}). When averaged over the five pairs, the correlation peaks at step 17 and stays within $0.01$ of that peak from step 15 to 22, which includes the step 20 used in Section~\ref{subsec:early-stopping}. We can also choose each setting's step without its own outcomes: reading each setting at the average of the other four settings' best steps (i.e. the step with the highest correlation) gives a mean of $0.68$. Reading it at the peak of the other four settings' \emph{averaged curve} gives $0.63$, compared to $0.62$ for the endpoint, $0.69$ for the peak and $0.71$ for step 20. 

\paragraph{Concentration of the simulated policy.}
The simulated policy is a softmax over each prompt's $m$ bank completions. \Cref{tab:entropy}
reports its perplexity $\exp(\bar H)$, where $\bar H$ is the entropy over completions averaged over
prompts. This is the effective number of completions per prompt, $m$ at step 0. By the end, the
median lies between 1.3 and 2.7 on every setting. 

\begin{table}[t]
\centering
\small
\begin{tabular}{llrrrrrr}
\toprule
 & & & \multicolumn{5}{c}{step} \\
\cmidrule(l){4-8}
task & model & $m$ & 10 & 20 & 50 & 100 & end \\
\midrule
MATH  & Qwen2.5-1.5B       & 256 & 230.5 & 114.8 &  9.8 & 4.7 & 2.6 \\
      & Qwen2.5-7B         & 512 & 396.6 & 225.9 & 31.4 & 7.4 & 2.7 \\
      & Llama-3.1-8B       & 256 &  20.0 &  11.9 &  3.8 & 1.9 & 1.3 \\
MBPP+ & Qwen2.5-Coder-1.5B & 256 &   5.8 &   3.4 &  2.1 & 1.7 & 1.6 \\
      & Qwen2.5-Coder-7B   & 512 &  76.2 &  13.2 &  3.4 & 2.3 & 2.1 \\
\bottomrule
\end{tabular}
\caption{Effective number of completions per prompt of the simulated policy, $\exp(\bar H)$
(perplexity), which starts at $m$. Median over verifiers. "end" is the last step of the
training budget.}

\label{tab:entropy}
\end{table}

\paragraph{Under-predicted judge.}
On the endpoint readout prediction for Qwen2.5-7B, we can observe 53 verifiers ending more than 0.10 below their measured accuracy and 13 end more than 0.10 above. All 18 Gemma-3-12B verifiers are among the
53. \Cref{fig:trajectory} shows one of them. In the simulation, accuracy rises from 0.470 to 0.519 at step 11 and then falls to 0.288, while the judge's reward approaches 0.99. In the real run, accuracy goes from 0.454 to 0.545 and the judge's reward reaches only 0.82.

\subsection{Bank patching}
\label[appsec]{app:patch}
The bank holds samples from $\pi_0$ only, while training moves the policy away from $\pi_0$. For
Qwen2.5-7B on MATH, we test how much of the simulation's error is due to completions missing from
the bank. To do so, we patch the bank with completions from late in each real run.

For each of the 126 verifiers, we build a patched bank from the verifier's training run.
\begin{itemize}
\item For each of the 1024 prompts, we take one of the 8 completions
  sampled for it at the last training step that drew it, chosen at random. These steps range from 211 to 300 (median 276) and are the same in every run.
\item Each patching completion replaces a randomly chosen bank completion of the same prompt with the same oracle label. Every prompt keeps $m = 512$ completions, and the bank's initial accuracy is unchanged. A patched bank differs from the original in 1024 of its 524{,}288 completions.
\item We compute $\nabla_\theta \log \pi_0(\cpl \mid \prm)$ for each donor and sketch it with the same CountSketch as the bank.
\end{itemize}

Patched completions start with weight $1/m$ like every other completion, although $\pi_0$ would rarely sample
them. We simulate each verifier on the bank patched by the corresponding post-RLVR samples,  
with the same settings as the unpatched simulation. Note that a patched bank contains completions from the run it predicts, so this cannot be seen as a predictor of any kind, but only as a diagnostic.

\paragraph{Result.}
Patching raises the Spearman correlation from $0.394$ to $0.587$ for the endpoint prediction and from
$0.876$ to $0.911$ at step 20. The improvement is one-sided. Consider the verifiers whose unpatched endpoint misses the measured accuracy by more than $0.10$. For the 13 over-predicted ones, the mean absolute error falls from $0.228$ to $0.052$. For the 53 under-predicted ones, it barely changes ($0.215$ to $0.197$). Adding late completions thus removes
most of the error where training ends worse than simulated, but not where the simulation collapses and training does not.

\subsection{Drift of gradient geometry}
\label[appsec]{app:drift}
The simulation keeps the kernel at $\theta_0$ for the whole trajectory. For Qwen2.5-7B on MATH and a smaller sub-bank, we test how the predictions on a smaller bank change when the kernel is instead computed from the gradients at the end of training.
\begin{itemize}
  \item We use the first 128 bank prompts, which are also the prompts on which the measured accuracy is evaluated, with 256 completions each (32{,}768 completions).
  \item We take the final weights $\theta_{300}$ of seven judge runs (chosen by hand). They range from healthy training (final accuracy $0.66$-$0.67$) over moderate final accuracy ($0.58$, $0.42$) to collapse ($0.16$, $0.02$). 
  \item For each endpoint, we recompute $\nabla_\theta \log \pi_{\theta_{300}}(\cpl \mid \prm)$ for the same 32{,}768 completions and sketch it with the same CountSketch as the $\theta_0$ kernel.
  \item We run the simulation for each verifier using the $\theta_{300}$ kernel based on that verifier's RLVR run. Note that everything else is unchanged: the completions, labels and verdicts, the uniform initial policy over the completions, and the training settings. As a reference, we simulate RLVR for the same verifiers with the $\theta_0$ kernel on the same completion sub-bank.
\end{itemize}

\begin{figure}[t]
  \centering
  \includegraphics[width=0.5\linewidth]{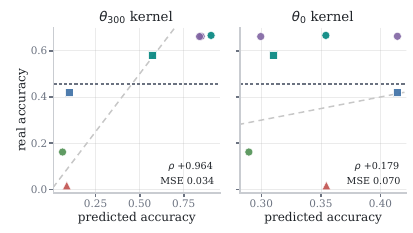}
  \caption{Seven Qwen2.5-7B runs on MATH, simulated on their first 128 prompts: endpoint prediction using the same verifier as in the corresponding training run,   with the kernel recomputed using that run's final model weights (left) and with the $\theta_0$ kernel (right), against the measured final accuracy. Horizontal line: initial accuracy.}
  \label{fig:drift}
\end{figure}

\paragraph{Result.}
For the endpoint readout, the simulation using the corresponding per-verifier post-RLVR $\theta_{300}$ kernels ranks the seven runs with a Spearman correlation of $0.964$ (MSE $0.034$). With the $\theta_0$ kernel on the same small sub-bank, the
correlation is $0.179$ (MSE $0.070$, \cref{fig:drift}). The $\theta_{300}$ predictions are more
extreme than the measured outcomes. The three runs that end near $0.66$ are predicted at $0.84$ to
$0.90$, and the two Llama-judge runs that end at $0.42$ and $0.16$ are predicted at $0.10$ and $0.06$. Interestingly, for the step-20 readout, both kernels rank the seven runs identically (Spearman $0.929$). With seven runs, these correlations are coarse.

\subsection{Increasing the projection dimension}
\label[appsec]{app:proj-dim}
In practice, we compute $X$ using gradient sketches with the CountSketch algorithm \citep{charikarFindingFrequentItems}, because full parameter gradients would be infeasible to store. This is sufficient because, in our simulation, the model enters the simulated dynamics only through pairwise inner products of tangent features, which CountSketch preserves in expectation. Once the approximate kernel has been constructed, the simulation requires no further backward passes through the model.

All kernels use CountSketch with $k = 2048$ buckets per parameter group\footnote{There is one parameter group per transformer layer and one group for all remaining parameters.} of the model (giving for example $59392$ as a sketch dimension in the case of Qwen2.5-7B).  We construct two sketches, one at $k = 16384$ and one at $k = 2048$ and simulate on both. The completions are the first $512$ per prompt of the separately drawn $1024 \times 4096$ Qwen2.5-7B/MATH bank (\cref{app:smaller-bank}), so the two simulations differ only in the sketch width. The eight times wider sketch moves the endpoint correlation by $0.001$, leaves the correlation at step 20 unchanged, and changes no verifier's predicted accuracy by more than $0.033$.

\subsection{Oracle label cost}
\label[appsec]{app:labels}
Our experiments use oracle labels $\ora_{q,m}$ for the whole bank to evaluate the simulated policies in \cref{eq:sim}. It is desirable to use significantly fewer oracle labels than a full training run with the oracle verifier would require. The oracle labels are used when computing the predicted accuracy $\widehat \Urate_T^{(r)}$ from the simulated endpoint $p_T^{(r)}$. We measure how many oracle labels the prediction actually needs.

A training run with the oracle verifier would need $B \cdot G \cdot T$ completions to be labeled ($B$: prompts per step, $G$: group size, $T$: steps), i.e.\ $115{,}200$ (Qwen2.5-1.5B), $57{,}600$ (Qwen2.5-7B), $192{,}000$ (Llama-3.1-8B) and $28{,}800$ (both Qwen2.5-Coder models). The bank sizes translate into $2.3$, $9.1$, $1.4$, $3.4$ (Coder-1.5B) and $6.7$ (Coder-7B) runs, respectively. We now reduce the number of labels used by sampling labels. In the following, we will report the label counts as \emph{multiples of training runs} in the corresponding settings.

\paragraph{Importance sampling.}
  For each readout (endpoint, step 20 or peak), a set of oracle labels is used to estimate the predictions for all verifiers $\rew_1, \dots, \rew_R$. It is drawn from
  $\bar p(\,\cdot \mid \prm)$, the average of all simulated policies that the readout uses,
  \begin{equation*}
  \bar p(\,\cdot \mid \prm) \propto
  \begin{cases}
  \sum_{i=1}^{R} p_{T_i}^{(\rew_i)}(\,\cdot \mid \prm) & \text{endpoint,}\\
  \sum_{i=1}^{R} p_{20}^{(\rew_i)}(\,\cdot \mid \prm) & \text{step 20,}\\
  \sum_{i=1}^{R} \sum_{t \in \mathcal T} p_{t}^{(\rew_i)}(\,\cdot \mid \prm) & \text{peak,}
  \end{cases}
  \end{equation*}
  where $T_i$ is the step at which the accuracy of the run with $\rew_i$ is measured and $\mathcal T$ contains every fifth step up to the horizon $T$. A budget of oracle labels is spread evenly over the prompts, with any remainder going to uniformly random prompts. A budget below the number of prompts gives one label each to a uniformly random subset of them. Let $n_\prm$ be the number of completions $\cpl_{\prm,m_1}, \dots, \cpl_{\prm,m_{n_\prm}}$ a prompt $\prm$ receives, which are drawn independently from $\bar p(\, \cdot \mid \prm)$ and labeled by the oracle. For every verifier $\rew$ and every step $t$ the readout uses, we then estimate the inner sum of \cref{eq:sim} by
  \begin{equation*}
  \sum_{m=1}^{M} p_t^{(\rew)}(\cpl_{\prm,m} \mid \prm)\ora_{\prm,m} \approx \frac{1}{n_\prm} \sum_{i=1}^{n_\prm} \frac{p_t^{(\rew)}(\cpl_{\prm,m_i} \mid \prm)}{\bar p(\cpl_{\prm,m_i}
  \mid \prm)} \ora_{\prm,m_i}
  \end{equation*}
  and average over the prompts that received labels, which are all of $Q$ unless the budget is smaller than the number of prompts. This estimator is unbiased. Youden's index $\Jidx$ and precision receive the same number of labels, drawn uniformly from each prompt's completions. We draw $50$ label sets per label budget, and sweep from $0.005$ runs up
  to the bank size. We then report the median and the 5th/95th percentiles of the Spearman correlation with the accuracy after RLVR. Because the peak is only taken over every fifth step, using all labels it gives $0.44$ instead of $0.54$ (\cref{tab:main}) on Llama-3.1-8B, and differs at most by $0.012$ on the other pairs.

\begin{figure}[t]
    \centering
    \includegraphics[width=\linewidth]{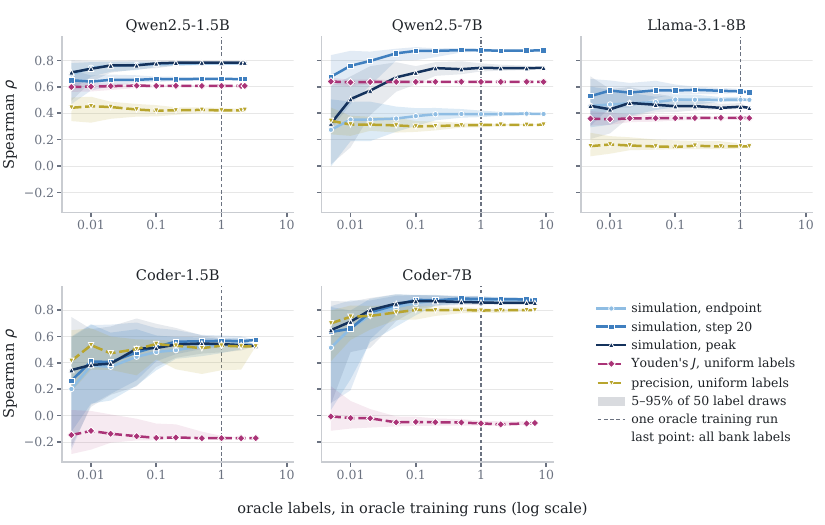}
    \caption{Spearman correlation of each predictor with the accuracy after RLVR against the number of oracle labels, in oracle training runs. The readouts of the simulation use importance-sampled labels, and Youden's $\Jidx$ and precision the same amount of uniformly drawn labels.}
    \label{fig:labels}
  \end{figure}

  \paragraph{Result.}
  \Cref{fig:labels} shows the results. With $0.05$ equivalent RL runs, the median readouts on MATH are within $0.04$ of their values with all labels, except the peak of Qwen2.5-7B ($0.67$ instead of $0.74$). With $0.1$ runs, every readout on every model-task pair is within $0.04$, except on Qwen2.5-Coder-1.5B, where the gap reaches $0.05$. With $0.05$ runs, every readout that is above $\Jidx$ and precision with all labels stays above them in the median over label draws, except on Qwen2.5-Coder-1.5B.

\subsection{Which part of the simulation matters?}
\label[appsec]{app:controls}

The simulation uses the judges' verdicts on the bank %
and the Gram matrix $K = XX^\top$ (Section~\ref{sec:frozen-kernel}). To test which parts of $K$ carry the prediction, we replace it by three control kernels:
\begin{itemize}
    \item \emph{Gradients shuffled per prompt.} The rows of $X$ are randomly permuted among the completions of each prompt (mean over three permutations).
    \item \emph{Within-prompt kernel only.} We remove entries between completions of different prompts from the kernel.
    \item \emph{$K = cI$.} We set $K$ to be a multiple of the identity matrix, with $c$ the mean of the diagonal of $K$.
\end{itemize}
Additionally, we report the simulation after a single step, and per-prompt precision and per-prompt $\Jidx$, which are computed within each prompt and averaged over the prompts ($\Jidx$ over the prompts with both correct and incorrect completions).
\begin{table}[]
\small
      \setlength{\tabcolsep}{4pt}
    \centering
   \begin{tabular}{lrrrrrr}
\toprule
& Qwen2.5 & Qwen2.5 & Llama & Coder & Coder & \\
& 1.5B & 7B & 3.1-8B & 1.5B & 7B & mean \\
\midrule
\multicolumn{7}{l}{\textit{simulation read at the endpoint}} \\
\quad full kernel & \underline{+0.778} & +0.394 & +0.502 & \underline{+0.533} & \textbf{+0.873} & \underline{+0.616} \\
\quad gradients shuffled per prompt & +0.620 & +0.457 & +0.327 & +0.342 & +0.478 & +0.445 \\
\quad within-prompt kernel only & +0.307 & +0.412 & +0.410 & +0.465 & $-$0.237 & +0.271 \\
\quad $K = cI$ & +0.624 & +0.572 & +0.476 & +0.077 & $-$0.030 & +0.344 \\
\multicolumn{7}{l}{\textit{simulation read at the peak}} \\
\quad full kernel & \textbf{+0.787} & \textbf{+0.743} & +0.536 & +0.527 & \underline{+0.865} & \textbf{+0.692} \\
\quad gradients shuffled per prompt & +0.621 & +0.458 & +0.322 & +0.345 & +0.478 & +0.445 \\
\quad within-prompt kernel only & +0.560 & \underline{+0.695} & \textbf{+0.576} & +0.426 & $-$0.109 & +0.430 \\
\quad $K = cI$ & +0.624 & +0.572 & +0.301 & +0.077 & $-$0.030 & +0.309 \\
\multicolumn{7}{l}{\textit{simulation read after one step}} \\
\quad full kernel & +0.402 & +0.372 & \underline{+0.541} & $-$0.037 & $-$0.353 & +0.185 \\
\multicolumn{7}{l}{\textit{verdicts only}} \\
\quad per-prompt precision & +0.503 & +0.371 & +0.301 & \textbf{+0.563} & +0.828 & +0.513 \\
\quad per-prompt $J$ & +0.576 & +0.590 & +0.311 & $-$0.181 & $-$0.041 & +0.251 \\
\bottomrule
\end{tabular}
\caption{Spearman correlation between each predictor and the accuracy after RLVR, per model-task pair and averaged over the five pairs. Bold text marks the best and underlined text the second best value of each column.}
\label{tab:controls}
\end{table}

\paragraph{Result.} \Cref{tab:controls} shows the results. Every control kernel lowers the mean correlation at both readouts, and shuffling the gradients alone lowers it at the peak from $0.69$ to $0.44$, on every pair. The full kernel is worse only on Qwen2.5-7B at the endpoint, on Llama-3.1-8B (against a single simulation step at both readouts, and the within-prompt kernel at the peak), and against per-prompt precision on Qwen2.5-Coder-1.5B.

\subsection{Uncertainty}
\label[appsec]{app:uncertainty}

\paragraph{Related verifiers.} Note that we are using 7 different judge models with different prompts and thresholds. Since one judge model might share its errors across the templates and thresholds, we conduct a robustness check. We consider the data points corresponding to one judge model as a \emph{cluster} and use a \emph{cluster bootstrap} \citep{davison1997bootstrap}. Within each setting, we draw seven judge models with replacement, keep all verifiers of each drawn model, and recompute the mean over the five settings of each readout's Spearman correlation minus each baseline's ($4000$ draws). \Cref{tab:uncertainty} shows the $95\%$ intervals. All
of these intervals exclude zero at step 20 and at the peak, and all but those against per-prompt precision and early RL at the endpoint. 
 \begin{table}[t]
    \centering
\resizebox{\linewidth}{!}{%
  \begin{tabular}{lrrrrr}
  \toprule
  readout minus & $J$ & precision & accuracy & prec$_{\prm}$ & early RL \\
  \midrule
  endpoint & $+0.34$ {\scriptsize $[0.09, 0.57]$} & $+0.17$ {\scriptsize $[0.01, 0.33]$} & $+0.24$ {\scriptsize $[0.02, 0.43]$} & $+0.10$ {\scriptsize $[-0.05, 0.24]$} & $+0.18$ {\scriptsize $[-0.01, 0.36]$} \\
  step 20 & $+0.43$ {\scriptsize $[0.19, 0.65]$} & $+0.27$ {\scriptsize $[0.08, 0.43]$} & $+0.33$ {\scriptsize $[0.10, 0.54]$} & $+0.19$ {\scriptsize $[0.02, 0.35]$} & $+0.27$ {\scriptsize $[0.11, 0.42]$} \\
  peak & $+0.42$ {\scriptsize $[0.18, 0.64]$} & $+0.25$ {\scriptsize $[0.09, 0.40]$} & $+0.31$ {\scriptsize $[0.10, 0.51]$} & $+0.18$ {\scriptsize $[0.03, 0.32]$} & $+0.25$ {\scriptsize $[0.08, 0.41]$} \\
  \bottomrule
  \end{tabular}}

    \caption{Mean over the five model-task settings of each readout's Spearman correlation minus each baseline's
    (\cref{tab:main}), with $95\%$ intervals from \emph{cluster bootstrap} with respect to judge models. Early RL ranks the
    verifiers by the accuracy of their real training runs after $20$ steps ($26$ on Llama-3.1-8B).}
    \label{tab:uncertainty}
  \end{table}

\paragraph{Training seed.}
We ran RLVR for the 21 verifiers of the Qwen2.5-Coder-1.5B/MBPP+ setting on nine additional data seeds ($189$ additional RLVR runs). \Cref{tab:seeds} shows the Spearman correlations of \cref{tab:main} as mean $\pm$ standard error over the ten seeds. The simulation and precision predict equally well on this setting (endpoint minus precision: $+0.02 \pm 0.03$), and the peak readout beats Youden's $J$ on every seed. For $15$ of the $189$ new runs, we observed both the judge's reward and the oracle accuracy averaging below $0.05$ over the last $50$ steps. So unlike in reward hacking, the judge rejected their completions too. On their other seeds, the same verifiers reach a median final accuracy of $0.15$ to $0.50$. \Cref{tab:seeds} includes these failed runs. Without them, endpoint minus precision is $-0.02 \pm 0.03$, and the peak readout still beats $J$ on every seed.

\begin{table}[t]
  \centering
  \small
  \begin{tabular}{lcc}
  \toprule
   & seed 44 (\cref{tab:main}) & ten seeds, mean $\pm$ SE \\
  \midrule
  simulation, endpoint & $+0.53$ & $+0.45 \pm 0.04$ \\
  simulation, step 20 & $+0.57$ & $+0.50 \pm 0.03$ \\
  simulation, peak & $+0.53$ & $+0.45 \pm 0.04$ \\
  Youden's $J$ & $-0.17$ & $-0.01 \pm 0.03$ \\
  precision & $+0.52$ & $+0.43 \pm 0.03$ \\
  accuracy & $+0.36$ & $+0.21 \pm 0.03$ \\
  early RL & $+0.46$ & $+0.55 \pm 0.05$ \\
  \bottomrule
  \end{tabular}
  \caption{Spearman correlation with the outcome on Qwen2.5-Coder-1.5B, MBPP+. Mean
  $\pm$ standard error is taken over ten data seeds. Early RL is read on each seed's own run.}
  \label{tab:seeds}
\end{table}

\subsection{Computational cost}

\label[appsec]{app:cost}
We report compute in GPU-hours, which are obtained from the wall-clock time of each job times the number of GPUs it used. The predictions ran on NVIDIA GH200 GPUs, except for Qwen2.5-Coder-7B, which ran on A100 GPUs. \Cref{tab:cost-stages} shows the cost of each stage. We count a bank job only up to the end of the generation, because the oracle labels are then computed on the CPU. The simulation itself is cheap and could also run on a CPU, given enough memory for the sketched gradients (23 to 125\,GB in float32). Note that these costs depend on implementation and on how well each job utilizes the GPUs.

The \emph{cost of one training run} is the mean cost of the paper's training runs that ran on the prediction's GPU type.\footnote{No Coder-1.5B run used GH200 GPUs, so we use all its runs, which used A100, B200 and H100 GPUs.} We compare the cost of our prediction with \emph{RL-to-$t$}, which trains every verifier with RLVR for $t$ steps and ranks the verifiers by their oracle accuracy at step $t$. The cost of RL-to-$t$ is the part of these runs it needs: the start-up and the training steps up to $t$, plus one validation pass to read the accuracy on MATH (on MBPP+, the accuracy comes from the unit tests on that step's training rollouts, which run on the CPU). For any number of verifiers, we can now ask: is it cheaper to predict them with the simulation, or to train them with RL-to-$t$, for the smallest $t$ at which RL-to-$t$ ranks them as well as the simulation's peak readout (in Spearman correlation)?\footnote{The accuracy is read only every 10 to 20 steps, so we interpolate the Spearman correlation and the cost of RL-to-$t$ linearly between these readings.} We call the number of verifiers from which on the simulation is cheaper the \emph{break-even point}. Note that this point heavily depends on the size of the bank (as discussed in the following paragraph).

\begin{table}[t]
    \centering
    \small
    \begin{tabular}{llrrrrrr}
    \toprule
     & GPU & bank & judges & gradients & simulation & total & one training run \\
    \midrule
    Qwen2.5-1.5B & GH200 & 1.6 & 23.3 & 22.2 & 0.06 & 47.2 & 11.0 \\
    Qwen2.5-7B   & GH200 & 6.4 & 59.7 & 99.8 & 0.10 & 165.9 & 15.9 \\
    Llama-3.1-8B & GH200 & 2.2 & 19.0 & 46.6 & 0.06 & 67.8 & 29.1 \\
    Coder-1.5B   & GH200 & 0.3 & 6.0 & 5.8 & 0.01 & 12.1 & 2.9$^*$ \\
    Coder-7B     & A100  & 2.2 & 32.1 & 69.1 & -- & 103.5 & 8.9 \\
    \bottomrule
    \end{tabular}
    \caption{GPU-hours of each stage of a prediction for all 126 verifiers and the \emph{cost of one training run}. The bank includes loading the model and generating, but not the oracle labels, which run on the CPU. $^*$On A100, B200 and H100 GPUs. On Coder-7B, two judge jobs ran on H100 GPUs (1.4 GPU-hours), and the simulation was not timed.}
    \label{tab:cost-stages}
\end{table}

\begin{figure}[t]
    \centering
    \includegraphics[width=1\linewidth]{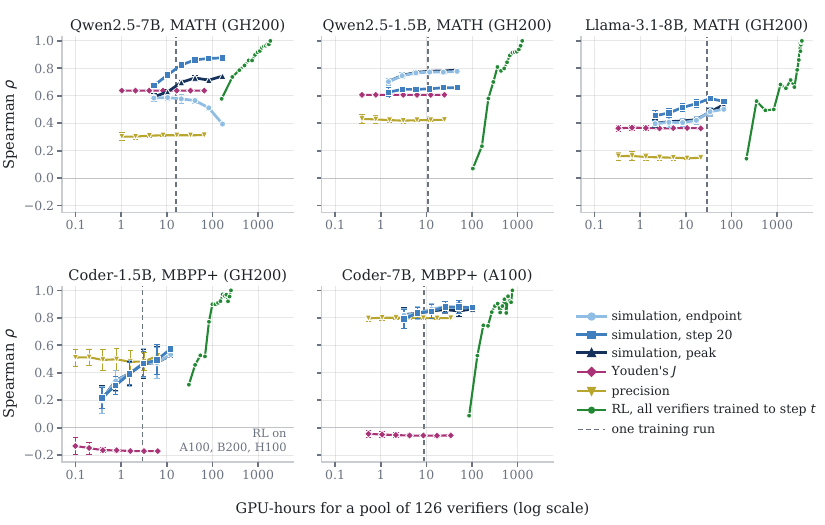}
    \caption{Spearman correlation with the accuracy after RLVR against GPU-hours for a pool of 126 verifiers. The dashed line marks one training run. The simulation, Youden's $J$ and precision are also shown with smaller banks (mean over random subsets, with the cost scaled by the number of completions). RL-to-$t$ is shown at every step $t$ at which the accuracy was read. On Llama-3.1-8B and the Coder settings, the Spearman correlations are computed on the 21 trained verifiers.}
    \label{fig:cost}
\end{figure}

\paragraph{Result.}
Most of the cost of the simulation lies in the bank and the gradients, which are computed once per setting. Each further verifier adds only its simulation and its share of a judge pass, whereas RL-to-$t$ must train every verifier. With the full bank, the break-even point lies between 10 verifiers (Qwen2.5-1.5B) and 59 (Qwen2.5-7B). A smaller bank lowers it considerably, at little loss in quality on average (\cref{fig:cost}). For example with 64 completions per prompt in every setting (an eighth or a quarter of the bank), the mean Spearman correlation of the peak readout drops only from $0.69$ to $0.64$, still above the confusion-matrix baselines on average, and the break-even point lies between 3 (Qwen2.5-1.5B) and 8 (Qwen2.5-7B) verifiers. In practice, the simulation thus pays off as soon as more than a handful of verifiers are compared. Most of the remaining cost lies in the gradients and the judges' verdicts, so computing them more cheaply, for example by choosing which completions enter the bank, is a natural direction for reducing it further.

Note that on Qwen2.5-7B, the endpoint readout gets worse with more completions per prompt ($0.58$ with 16, $0.39$ with all 512), while the peak readout improves. The drop comes mostly from the verifiers of Gemma-3-12B, which the endpoint increasingly under-predicts. By the endpoint, the simulated policy has collapsed onto a few completions per prompt (see \cref{app:entropy}). This may explain why the endpoint is sensitive to the bank and why earlier readouts predict better (as in Section~\ref{subsec:ranking}).

For reference, the 315 training runs of \cref{tab:main} took about 4{,}600 GPU-hours on GH200, A100, H100 and B200 GPUs, and the five predictions about 400 GPU-hours.

\end{document}